\documentclass{dexgem-report}
\usepackage{amsmath,amssymb}
\usepackage{booktabs}
\usepackage{tabularx}
\usepackage{multirow}
\usepackage{cleveref}

\definecolor{DexRowOurs}{HTML}{F0F5FD}
\definecolor{DexCodeBg}{HTML}{F7F9FC}

\title{Anneal: Hand Pose, Camera Trajectory, and Action Language from a Single World Model for Egocentric Video}
\reportdate{December 2026}

\author{%
  Pingxin Ku\affil{1,2} \and
  Runze Lv\affil{3} \and
  Siyuan Chen\affil{2} \and
  Jiahong Zhang\affil{2} \and
  Irvine Lu\affil{2} \and
  Xinlei Yi\affil{1}%
}
\affiliation{1}{Tongji University}
\affiliation{2}{DexGEM Lab}
\affiliation{3}{Shanghai Jiao Tong University}
\authornote{Correspondence: Irvine Lu \texttt{irvine@dex-gem.ai}}
\projectlink{https://anneal.dex-gem.com}

\begin{document}
\maketitle

%%%%%%%%%%%%%%%%%%%%%%%%%%%%%%%%%%%%%%%%%%%%%%%%%%%%%%%%%%%%%%%%%%%%%%%%%%%%%%%%
\begin{abstract}
Scaling dexterous robot manipulation from human egocentric video requires converting raw RGB recordings into frame-aligned supervision that places both hands and the head camera in metric 3D space while describing each hand's manipulation actions on the same timeline. Existing systems fragment this problem: 3D hand and camera estimators produce no language, vision-language annotators recover no metric geometry, and multi-model pipelines chain independent detectors, SLAM systems, depth estimators, and VLMs that compound occlusion dropouts, scale drift, and cross-modal desynchronization. We present \textbf{Anneal}, a unified egocentric video annotator built by parameter-efficient adaptation of a single frozen Cosmos~3 Mixture-of-Transformers (MoT) world model to solve action language, bimanual 3D hand pose, and metric head-camera trajectory at once across monocular and synchronized stereo RGB streams. Rather than running lightweight detectors frame-by-frame, Anneal processes a video clip at a time in one pass: clip-level execution amortizes the large 15.2B backbone into high single-GPU throughput via deterministic single-forward action readout, while bidirectional temporal context and pretrained world priors provide implicit infilling and robustness against occlusion and misdetection without any hand detector. Within this unified backbone, the generation tower is adapted with camera-intrinsics conditioning to regress continuous 3D hand skeletons and metric camera motion, while the understanding tower emits untimed macro activities interleaved with explicit dual-slot per-hand timelines. Across ARCTIC, HOT3D, and EgoStandard, Anneal achieves near-complete hand coverage (1.000 / 0.992 / 1.000 frame accuracy) and leading penalized 3D pose accuracy (15.33 / 15.22 / 9.19~mm MP-p), while recovering metric-scale camera trajectories natively (arc-length ratios 0.941 / 0.987) that reach 14.4 and 13.3~mm translation RPE with lightweight KLT bundle adjustment. To evaluate bimanual action language directly against video without single-reference penalties, we introduce \textbf{AnnealBench}, on which Anneal scores 69.33 overall across 49 egocentric manipulation clips---exceeding the unadapted Cosmos~3 backbone by +7.47 points (61.86) and performing comparably to proprietary GPT-6.3 Astra (72.39) with the highest transition precision (0.820)---while returning all geometric and semantic outputs in 6.7~s per 16-second clip on one GPU. Scaling egocentric training data to 20,000~hours reduces wrist position error by 61\% (57.9 to 22.5~mm) and finger pose error by 48\% (12.7 to 6.6~mm) log-linearly without saturation.
\end{abstract}

\section{Introduction}

\label{sec:intro}

Human egocentric video captures dexterous manipulation across kitchens, workshops, laboratories, and retail spaces at a scale that teleoperation cannot match. Turning that footage into supervision usable by manipulation policies demands three synchronized signals on a single clock: continuous bimanual 3D hand articulation, a metric-scale head-camera trajectory that anchors both hands in a common world frame, and temporally grounded action language that separates what each hand does over time.

Current annotation stacks split these requirements across disjoint models. Single-frame hand estimators \cite{pavlakos2024reconstructing,potamias2025wilor} and SLAM-coupled pipelines \cite{yu2025dyn,zhang2025hawor} rely on frame-by-frame hand detectors that drop occluded or motion-blurred hands, then stitch monocular camera poses with external depth networks whose scale errors corrupt world-space hand positions. Recent end-to-end video models recover hands and cameras jointly \cite{wang2026surprising,zhu2026mint,li2026v}, yet output no language labels. Conversely, dense temporal segmentation and subtask captioners \cite{macrodata2026_segmenting_robot_video_into_actionable_subtasks,leng2026flora} produce text without metric geometry. Multi-model data engines such as VITRA \cite{li2026scalable} and Open-AoE \cite{li2026open} therefore chain four or more specialized networks, accumulating upstream dropouts and clock mismatches across stages.

Unifying geometric and semantic egocentric annotation inside a single model poses a fundamental tension. On one hand, conventional frame-by-frame pipelines are structurally brittle: whenever a hand is occluded by a manipulated object, blurred by rapid head motion, or clipped at the frame edge, independent per-frame detectors fail outright, breaking both hand tracks and downstream SLAM scale alignment. On the other hand, adapting a multi-billion-parameter pretrained world model into a high-throughput annotator appears mismatched to the demands of a data engine, since generative video backbones are designed for slow, stochastic multi-step sampling rather than fast, metric-accurate 3D supervision at tens-of-thousands-of-hours scale. We show that a pretrained omnimodal Mixture-of-Transformers (MoT) world model---specifically Cosmos~3 \cite{agarwal2026cosmos}, which pairs a vision-language understanding tower (UND) with a bidirectional video-and-action generation tower (GEN) \cite{liang2024mixture}---resolves this tension through three core insights: (1)~\textbf{Strong pretraining + PEFT unifies all three annotations at once:} applying lightweight parameter-efficient adapters to one frozen 15.2B MoT backbone transfers pretrained semantic, visual, and physical-motion priors directly to action language, bimanual 3D hand pose, and metric head-camera trajectory without training or chaining separate specialist models. (2)~\textbf{Clip-level processing amortizes a large backbone into data-engine throughput:} instead of running frame-by-frame networks, processing a video clip at a time---paired with deterministic single-forward action readout rather than iterative diffusion sampling---amortizes the 15.2B backbone across the whole clip, achieving 6.7~s per 16-second clip on a single GPU (4$\times$ faster than a per-frame hand detector alone). (3)~\textbf{Whole-clip modeling supplies implicit infilling and world priors:} attending bidirectionally across a full clip inside a pretrained world model endows the annotator with implicit temporal infilling and physical continuity, recovering occluded, blurred, or momentarily unseen hands directly without any detector gate while maintaining coherent metric scale across frames.

\begin{figure}[t]
\centering
\includegraphics[width=\textwidth]{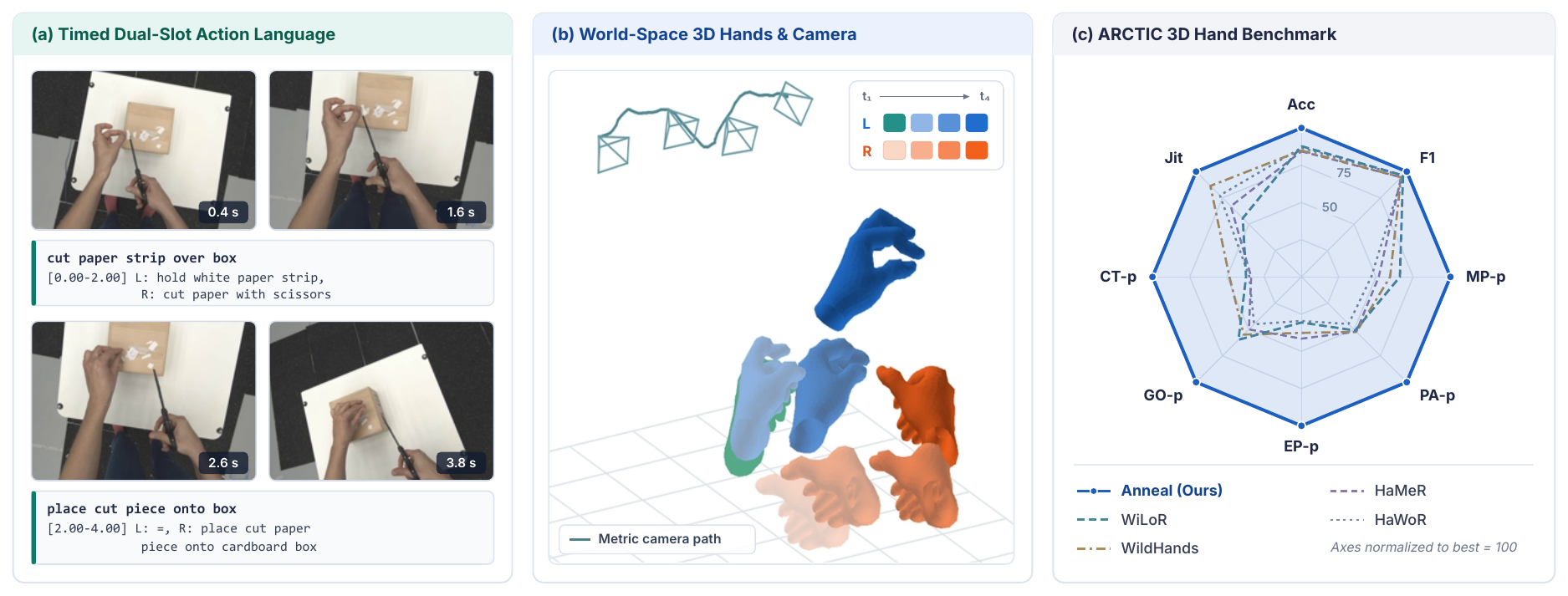}
\caption{\textbf{Anneal unifies geometric and semantic annotation of egocentric video on one timeline.} From monocular or synchronized stereo egocentric video, one adapted Cosmos~3 world model produces (a)~temporally grounded dual-slot bimanual action language (\texttt{L:}/\texttt{R:}/\texttt{=}), (b)~metric-scale camera frusta and world-space 3D hand trajectories (MANO meshes fitted to predicted 21-joint skeletons for visualization, ordered $t_{1}\!\rightarrow\!t_{4}$), and (c)~leading camera-space hand accuracy across all penalized metrics on ARCTIC (Table~1; axes normalized to best~=~100).}
\label{fig:teaser}
\end{figure}

Building on these insights, we introduce \textbf{Anneal}, a unified clip-level egocentric video annotator adapted from a single frozen Cosmos~3 MoT backbone (Figure~\ref{fig:teaser}). Handling monocular RGB and synchronized stereo RGB video in a unified manner, Anneal repurposes GEN's inverse-dynamics interface into a deterministic, zero-query single-forward clean-action regressor conditioned on camera intrinsics (and stereo baseline cues when available), directly outputting continuous 21-joint camera-space hand skeletons, per-step camera deltas, and direct head anchors that fuse in closed form without iterative optimization; optional KLT bundle adjustment (and extrinsic-gated IMU fusion) further refines long-horizon camera orientation without external depth networks. For semantic annotation, Anneal adapts UND to emit an explicit dual-slot bimanual action grammar that interleaves untimed macro activities with parallel left/right timelines and explicit state-carry tokens, trained with structured prefix recovery and bounded unlikelihood to curb exposure bias. As a clean training detail to keep both modalities aligned inside one checkpoint, we co-train pose and language jointly through a shared low-rank adapter on UND, avoiding the conditioning mismatch introduced by post-hoc adapter swapping. Finally, because matching fine-grained bimanual timelines against a single human reference penalizes valid finer descriptions and misses autoregressive failure modes such as stale action repetition, we introduce \textbf{AnnealBench}, a reference-free video-grounded benchmark that verifies per-hand action timelines directly against egocentric footage across temporal fidelity, visual grounding, and structural validity.

Our main contributions are as follows:

\begin{itemize}
\item \textbf{Unified clip-level world-model annotation via PEFT.} We show that parameter-efficient adaptation of a single frozen 15.2B MoT world model solves bimanual 3D hand pose, metric head-camera trajectory, and structured per-hand action language at once. Clip-level execution amortizes the large backbone into 6.7~s single-GPU throughput while harnessing bidirectional context and pretrained world priors for implicit temporal infilling against occlusion and misdetection.
\item \textbf{Detector-free 3D hand and metric camera reconstruction.} By formulating pose annotation as clip-level bidirectional single-forward regression across monocular and stereo RGB with intrinsics conditioning and closed-form delta-anchor fusion, Anneal achieves 1.000 / 0.992 / 1.000 frame accuracy and leading penalized 3D pose errors across ARCTIC, HOT3D, and EgoStandard, while natively recovering metric camera scale (0.941 / 0.987 arc-length ratios) that lightweight KLT bundle adjustment refines to 14.4 / 13.3~mm RPE-T.
\item \textbf{Structured bimanual action language and AnnealBench.} We design a dual-slot bimanual language representation and introduce \textbf{AnnealBench}, a reference-free video-grounded benchmark for per-hand action language (to be released open source). Across 49 egocentric manipulation clips, Anneal reaches 69.33 overall---improving +7.47 points over unadapted Cosmos~3 Base (61.86) and matching proprietary GPT-6.3 Astra (72.39) within judge variance while leading on transition precision (0.820)---at 6.7~s single-GPU throughput for all geometric and semantic outputs combined.
\item \textbf{Log-linear data scaling to 20,000 hours.} Expanding egocentric training data to 20,000~hours cuts held-out wrist error by 61\% and finger pose error by 48\% along clean log-linear trajectories with no sign of saturation.
\end{itemize}

%%%%%%%%%%%%%%%%%%%%%%%%%%%%%%%%%%%%%%%%%%%%%%%%%%%%%%%%%%%%%%%%%%%%%%%%%%%%%%%%
\section{Related Work}

\label{sec:related}

\medskip\noindent\textbf{3D hand and camera pose from egocentric video.}\enspace Single-image transformers such as HaMeR \cite{pavlakos2024reconstructing}, WildHands \cite{prakash20243d}, and WiLoR \cite{potamias2025wilor} recover MANO \cite{romero2022embodied} meshes in the camera frame but lack temporal continuity and camera ego-motion. Video pipelines lift predictions into a shared world frame via SLAM: Dyn-HaMR \cite{yu2025dyn} optimizes interacting hands with SLAM trajectories, while HaWoR \cite{zhang2025hawor} couples a camera-space hand network with hand-masked DROID-SLAM \cite{teed2021droid}, a monocular depth estimator \cite{yin2023metric3d} for metric scale, and an occlusion infiller. More recent end-to-end models replace multi-stage pipelines with video backbones: ViDiHand \cite{wang2026surprising} and ACE-Ego-Hand \cite{liu2026ace} adapt video diffusion encoders for camera-space hands, while MINT \cite{zhu2026mint}, InfiniHand \cite{ren2026infinihand}, and V-JEPA Hand \cite{li2026v} jointly predict bimanual hands and camera motion. Standard evaluation benchmarks include ARCTIC \cite{fan2023arctic}, HOT3D \cite{banerjee2025hot3d}, HOI4D \cite{liu2022hoi4d}, and EgoSuite-Open100K \cite{lightwheel2026egosuite}. Anneal differs from these dedicated geometry estimators by jointly predicting camera-space hands, metric camera trajectories, and structured per-hand action language from one omnimodal world model.

\medskip\noindent\textbf{Action language and subtask annotation for embodied learning.}\enspace Temporal action segmentation \cite{farha2019ms,yi2021asformer} assigns closed-set frame labels, while dense video captioning \cite{krishna2017dense,yang2023vid2seq} localizes free-form event descriptions. In robotic manipulation, fine-grained language subtasks serve directly as intermediate policy conditioning \cite{zawalski2024robotic,intelligence2025pi_}. WGO-Bench \cite{macrodata2026_segmenting_robot_video_into_actionable_subtasks} and FLORA \cite{leng2026flora} formalize timestamped subtask segmentation and captioning for manipulation video, while large-scale data pipelines such as VITRA \cite{li2026scalable} and Open-AoE \cite{li2026open} assemble both language and 3D trajectories by chaining separate models. Whereas single-timeline formats collapse parallel bimanual manipulation into coarse clauses, Anneal introduces an explicit dual-slot grammar separating left-hand, right-hand, and coordinated actions alongside untimed macro activities.

\medskip\noindent\textbf{World models as perception and action backbones.}\enspace Cosmos~3 \cite{agarwal2026cosmos} is an omnimodal Mixture-of-Transformers \cite{liang2024mixture} whose reasoner tower (initialized from Qwen3-VL \cite{bai2025qwen3}) performs autoregressive vision-language generation and whose generator tower denoises video, audio, and egocentric action tokens. Recent works adapt Cosmos models for physical reasoning \cite{azzolini2025cosmos}, robot control \cite{kim2026cosmos}, 3D human motion synthesis \cite{fangyuan2026world2motion}, and contact-aware hand tracking \cite{moon2026rlhnd}, while P$^{3}$-WAM \cite{wu2026perceive} unifies perception and planning on Wan~2.2 \cite{wan2025wan}. Anneal demonstrates that both towers of one frozen Cosmos~3 backbone can be co-adapted simultaneously to deliver production-grade metric geometry and structured language annotation on a shared timeline.

%%%%%%%%%%%%%%%%%%%%%%%%%%%%%%%%%%%%%%%%%%%%%%%%%%%%%%%%%%%%%%%%%%%%%%%%%%%%%%%%
\section{Method}

\label{sec:method}

\begin{figure}[t]
\centering
\includegraphics[width=\textwidth]{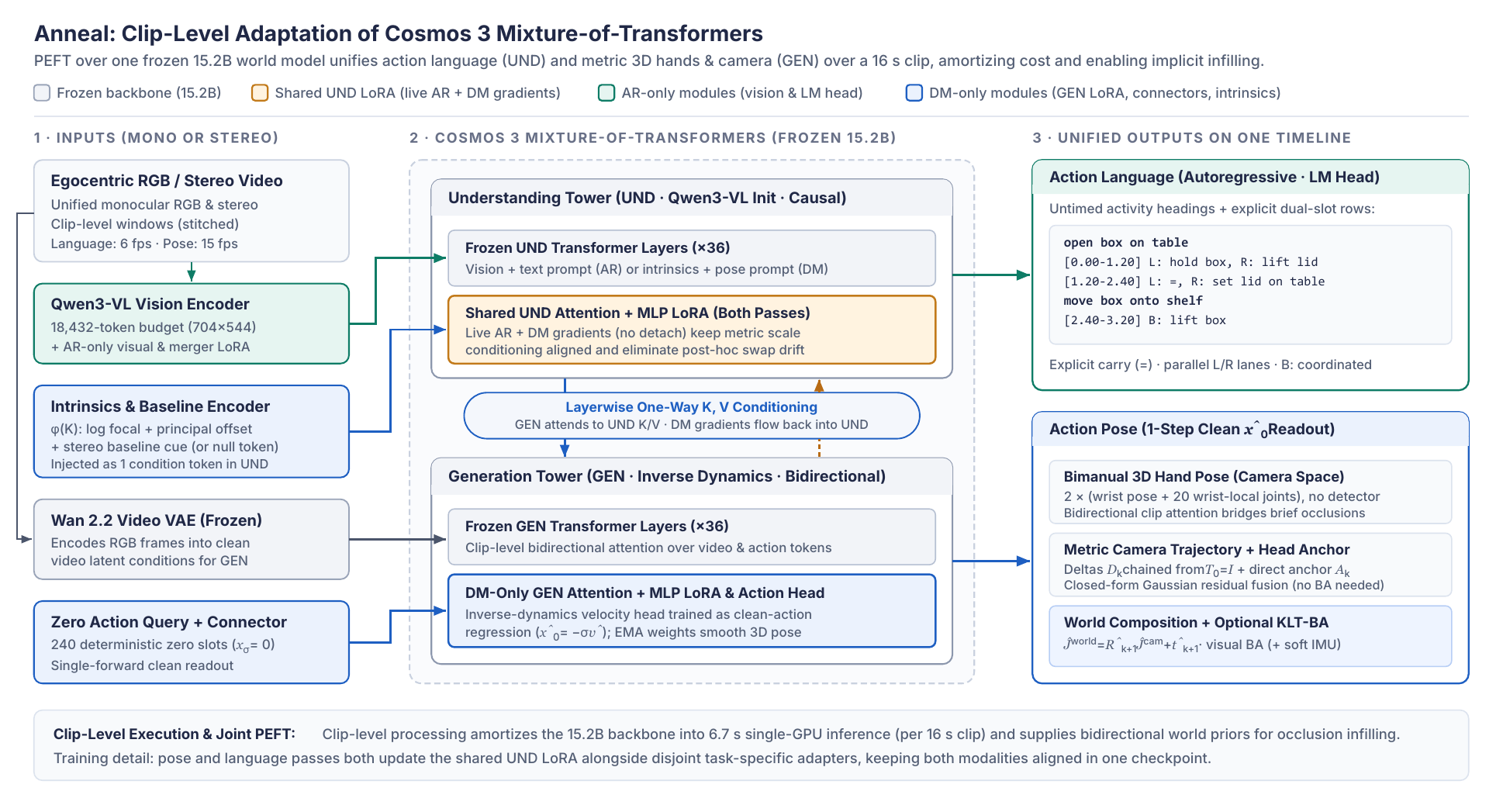}
\caption{\textbf{Clip-level Mixture-of-Transformers architecture of Anneal.} Parameter-efficient adaptation of one frozen 15.2B Cosmos~3 backbone unifies monocular and stereo RGB processing into structured per-hand action language (UND, teal) and metric 3D hands and head-camera trajectory (GEN, blue) at the clip level. Processing full video clips amortizes backbone cost into single-forward pose readout while providing bidirectional context and world priors for occlusion-robust infilling; a shared low-rank adapter on UND (amber) keeps both modalities aligned in one checkpoint.}
\label{fig:arch}
\end{figure}

Anneal processes egocentric video---handling monocular RGB and synchronized stereo RGB streams in a unified manner---and predicts three synchronized outputs on one shared timeline: bimanual 3D hand skeletons in camera and world coordinates, a metric-scale head-camera trajectory, and structured per-hand action language (Figure~\ref{fig:arch}). This section presents the core architectural and modeling choices behind Anneal; full mathematical derivations, supervision terms, and post-processing details appear in Appendices~\ref{app:a}--\ref{app:c}.

\subsection{Clip-Level World-Model Backbone and PEFT Design}

\label{sec:method-backbone}

Cosmos~3 implements a Mixture-of-Transformers (MoT) architecture with two parallel parameter paths at every layer: a causal \emph{understanding tower} (UND, initialized from Qwen3-VL) that processes language prompts, vision-encoder tokens, and calibration tokens, and a bidirectional \emph{generation tower} (GEN) that processes Wan~2.2 VAE video latents and action tokens. Coupling between the towers is one-way: each GEN layer attends to key--value (K/V) states produced by the corresponding UND layer, while UND never reads GEN. Building Anneal on this frozen 15.2B backbone via parameter-efficient fine-tuning (PEFT) unlocks three complementary advantages over frame-level pipelines: first, strong pretrained vision-language and physical-motion priors let lightweight low-rank adapters solve action language, bimanual 3D hand pose, and metric head motion in a single model; second, processing a full clip at once (implemented in 16-second windows stitched seamlessly across arbitrary-length recordings; Appendix~\ref{app:c3}) amortizes the large backbone across hundreds of frames into 6.7~s single-GPU throughput; and third, whole-clip bidirectional attention inside a pretrained world model provides implicit temporal infilling and physical continuity, recovering hands cleanly across severe occlusion and motion blur without a detector gate.

\medskip\noindent\textbf{Parameter-efficient adapter layout.}\enspace We keep the entire 15.2B backbone frozen and allocate lightweight low-rank adapters across the understanding tower (shared UND LoRA), the vision encoder and LM head (language branch), and the generation tower, action connectors, and intrinsics/stereo encoder (pose branch). Both branches are trained jointly in a single checkpoint so that geometric and semantic predictions share one aligned understanding representation without maintaining separate specialist models (Section~\ref{sec:exp-ablation}).

\subsection{Action Pose: Deterministic Single-Forward Readout and Metric Geometry}

\label{sec:method-pose}

\medskip\noindent\textbf{Detector-free wrist-frame representation.}\enspace For each clip window (implemented as 241 frames at 15~fps, i.e., 16~s, and stitched across longer videos via overlapping windows), the action pose pass encodes RGB frames through the frozen video VAE and outputs 240 action vectors covering every inter-frame transition. Rather than running a frame-by-frame hand detector or regressing parametric MANO pose angles, each action vector directly represents both hands via camera-space wrist translations, continuous 6D wrist rotations \cite{zhou2019continuity}, and 20 wrist-local 3D joint offsets, reconstructing all 21 joints per hand via rigid affine composition (Appendix~\ref{app:a1}). Because both hands always occupy fixed channels in the action stream and GEN attends bidirectionally across the full 16-second window, briefly occluded or motion-blurred hands are seamlessly interpolated from surrounding context rather than dropped.

\medskip\noindent\textbf{Deterministic single-forward clean readout.}\enspace Although GEN inherits a rectified-flow velocity parameterization \cite{liu2022flow}, egocentric pose annotation is a deterministic inverse problem: given observed pixels, the goal is an accurate metric estimate rather than diverse stochastic samples. Multi-step noisy denoising introduces unnecessary seed variance and can drift away from clean metric geometry. Anneal therefore feeds a deterministic zero action query at a fixed maximal noise level and trains the velocity head directly under an equivalent clean-action regression objective, decoding both hands and camera motion in \textbf{one network forward pass} via $\hat{x}_{0} = -\sigma \hat{v}$ (Appendix~\ref{app:a2}). This eliminates iterative sampling overhead and guarantees bit-consistent pose readouts.

\medskip\noindent\textbf{Unified monocular/stereo conditioning and closed-form delta--anchor fusion.}\enspace To handle monocular and synchronized stereo RGB cameras within one interface and resolve focal-length ambiguity, a lightweight linear intrinsics encoder maps normalized logarithmic focal lengths and principal-point offsets into a single UND condition token, falling back to a learned null embedding when calibration is unavailable. When a synchronized stereo right-eye RGB stream is present, the exact same backbone ingests the right view through the frozen video VAE with learned right-view token embeddings, an attention bias, and a compact baseline-scale cue---operating purely on RGB without any external depth-patch network (Appendix~\ref{app:a3}). Within the same action vector, Anneal jointly predicts per-step relative camera poses $D_{k} = T_{k}^{-1} T_{k+1}$ and direct first-frame-relative head anchors $A_{k} = T_{0}^{-1} T_{k+1}$, which naturally inherit metric scale from the co-predicted human hand geometry. Chaining $\hat{D}_{k}$ from identity origin $\hat{T}_{0} = I$ produces a locally smooth integrated trajectory ($\hat{\mathbf{R}}^{\mathrm{int}}_{k}$,\,$\hat{\mathbf{t}}^{\mathrm{int}}_{k}$) whose rotations are stable but whose translations can accumulate low-frequency drift, whereas the direct anchors $\hat{A}_{k}$ supply drift-free global translations $\hat{\mathbf{t}}^{\mathrm{anc}}_{k}$. To fuse them instantaneously \emph{without} optimizer-based bundle adjustment, Anneal applies a \textbf{closed-form low-frequency residual fusion}: the anchor-minus-integrated translation residual is smoothed with a temporal Gaussian filter (30-frame window at 15~Hz), zero-anchored at frame~0, and added back to $\hat{\mathbf{t}}^{\mathrm{int}}_{k}$ while preserving the smooth integrated rotations $\hat{\mathbf{R}}^{\mathrm{int}}_{k}$ (with a disagreement guard that falls back to the raw integrated path if anchor and integrated paths diverge; Appendix~\ref{app:a1}). Composing the fused camera trajectory with camera-space hands places both hands into a coherent world frame in milliseconds with zero iterative optimization.

\medskip\noindent\textbf{Multi-horizon camera and ray-consistent 2D supervision.}\enspace Two supervision mechanisms govern geometric accuracy (Appendix~\ref{app:b}). First, auxiliary metric camera losses supervise integrated relative pose errors across short and long temporal horizons (1~s to 16~s) together with direct anchor accuracy and path-anchor consistency, curbing cumulative rotational and translational drift. Second, independent image-space 2D reprojection losses supervise projected wrist and fingertip coordinates against pixel-aligned image detectors using depth-detached lateral residuals, paired with eccentricity-gated peripheral supervision at steep viewing angles where capture-rig labels and image boundaries diverge. Detaching camera depth inside the 2D residual corrects lateral ray alignment without destabilizing 3D depth estimation.

\subsection{Action Language: Explicit Dual-Slot Bimanual Grammar}

\label{sec:method-lang}

\medskip\noindent\textbf{Explicit dual-slot timelines for asynchronous bimanual manipulation.}\enspace Human manipulation is inherently bimanual and asynchronous: one hand frequently stabilizes or holds an object while the other executes a sequence of distinct sub-actions. Collapsing both hands onto a single undifferentiated timeline either loses per-hand specificity or forces redundant re-descriptions whenever only one hand changes state. Anneal instead samples each clip densely (\textbf{6~fps}, 97 frames per 16-second window at exact decoded presentation timestamps) and generates a compact, human-readable grammar that interleaves untimed macro activity headings with strictly monotonic timed rows:

\begin{center}
\setlength{\fboxsep}{9pt}\setlength{\fboxrule}{0.5pt}%
\fcolorbox{DexHairline}{DexCodeBg}{\parbox{0.92\linewidth}{\ttfamily\small\raggedright
\textbf{\color{DexSapphire}open box on table} \\{}
[0.00-1.20] L: hold box, R: lift lid \\{}
[1.20-2.40] L: =, R: set lid on table \\{}
\textbf{\color{DexSapphire}move box onto shelf} \\{}
[2.40-3.20] B: lift box \\{}
[3.20-4.50] L: support box, R: guide box onto shelf
}}
\end{center}

Every non-coordinated row explicitly specifies both hands (\texttt{L:} and \texttt{R:}), reserving \texttt{B:} for truly coordinated shared-object actions and \texttt{=} as an explicit state-carry symbol whenever one hand maintains its prior action across a transition in the other hand. Making continuation explicit decouples \emph{holding} from \emph{re-describing}: when the right hand sets down a lid while the left hand keeps holding the box, the model emits \texttt{L: =} instead of paraphrasing the left hand's hold and fabricating spurious transitions.

\medskip\noindent\textbf{Curbing exposure bias and allocating visual tokens.}\enspace Standard teacher-forced cross-entropy trains only on clean histories, leaving autoregressive rollouts vulnerable to stale-state repetition and heading loops once a single token drifts. Anneal combines role-weighted cross-entropy (emphasizing state transitions, carry decisions, and terminal boundaries) with carry-safe structured prefix corruption---injecting synthetic repetition prefixes that are masked from loss while supervising recovery to the clean continuation---and bounded negative-token unlikelihood regularization (Appendix~\ref{app:b3}). Equally critical is spatial resolution: raising temporal sampling from 2~fps to 6~fps under a fixed 12,288-token visual cap shrinks each frame to 576$\times$416 and blurs fine object labels. A systematic visual-token sweep (Section~\ref{sec:exp-ablation}) identifies \textbf{18,432 visual tokens} (704$\times$544 per frame at 6~fps) as the sharp Pareto knee that recovers fine-grained visual readability while keeping single-GPU training and inference efficient.

\subsection{Two-Timescale Weights and Optional Geometric Refinement}

\label{sec:method-refine}

Continuous 3D pose regression and discrete autoregressive text generation exhibit distinct optimization dynamics: exponential moving averaging (EMA) smooths high-frequency wrist placement jitter in the pose branch, whereas live adapter weights preserve sharp language transitions. Because pose-only modules and language adapters are cleanly decoupled around the shared UND weights, Anneal pairs EMA-smoothed pose modules with synchronized language adapters for deployment. Finally, beyond the fast closed-form delta--anchor fusion in Section~\ref{sec:method-pose}, when downstream applications require sub-degree world-space camera orientation on calibrated footage, Anneal supports an optional lightweight \textbf{KLT visual bundle adjustment (BA)} initialized directly from its metric camera trajectory using zero ground truth, with an optional extrinsic-consistency-gated soft IMU orientation factor solved \emph{jointly inside} BA rather than applied post-hoc (Appendix~\ref{app:c}).

%%%%%%%%%%%%%%%%%%%%%%%%%%%%%%%%%%%%%%%%%%%%%%%%%%%%%%%%%%%%%%%%%%%%%%%%%%%%%%%%
\section{Experiments}

\label{sec:exp}

\subsection{Benchmarks and Evaluation Protocols}

\label{sec:exp-setup}

We evaluate Anneal across four complementary axes covering camera-space hands, world-space geometry, structured action language on our proposed AnnealBench, and controlled design ablations:

\begin{itemize}
\item \textbf{Public 3D hand and camera benchmarks (231 windows).} Following the ViDiHand \cite{wang2026surprising} protocol, we evaluate camera-space hand pose on 35 consecutive 16-second windows (240 scored frames at 15~fps) from ARCTIC validation \cite{fan2023arctic}, 176 windows from the HaWoR split of HOT3D \cite{banerjee2025hot3d,zhang2025hawor} rectified to a 109$^{\circ}$ horizontal-FOV pinhole camera, and 20 windows across 19 manipulation tasks from EgoStandard \cite{lightwheel2026egosuite}. World-space camera trajectories and composed world-space hands are evaluated on all 211 camera-calibrated windows (ARCTIC + HOT3D) without scale fitting. Full metric definitions appear in Appendix~\ref{app:d}.
\item \textbf{Action language and throughput (AnnealBench, proposed; 49 clips).} Existing video-captioning and single-reference subtask benchmarks penalize finer bimanual decompositions whenever they differ from one coarse human split, while remaining blind to per-hand timing drift and stale repetition. We introduce \textbf{AnnealBench}, a model-agnostic, reference-free benchmark that verifies predicted dual-hand timelines directly against video frames across eight dimensions spanning temporal fidelity, visual grounding, and structural validity. AnnealBench and its evaluation API will be released open source under the MIT license.
\item \textbf{Controlled design ablations (100 clips).} To isolate visual token allocation, joint versus post-hoc adapter training, and calibration sensitivity under controlled conditions, we evaluate matched checkpoints on a five-domain monocular diagnostic panel (20 clips per domain across ARCTIC, HOT3D, EgoStandard, EgoPro, and an in-the-wild industrial manipulation domain) using deterministic zero-query single-forward $x_{0}$ readouts.
\item \textbf{Data scaling.} Held-out wrist position error and root-relative finger pose error are tracked as cumulative egocentric training footage grows from initial pretraining adaptation to 20,000~hours.
\end{itemize}

\subsection{Camera-Space Hand Pose}

\label{sec:exp-camhand}

\begin{figure}[t]
\centering
\includegraphics[width=\textwidth]{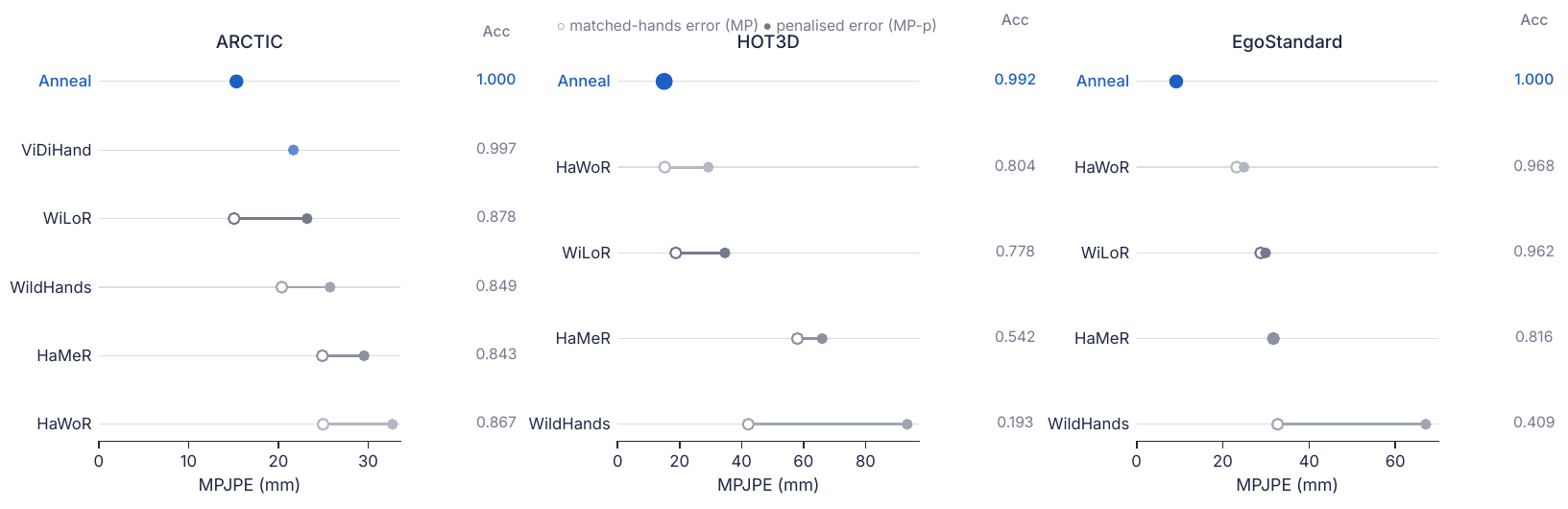}
\caption{\textbf{Eliminating the detector-dropout cliff.} Detector-based estimators suffer sharp jumps from true-positive MP to penalized MP-p on heavily occluded egocentric views (e.g., WiLoR 18.76~$\rightarrow$~34.61~mm on HOT3D). Anneal's detector-free 16-second bidirectional action stream keeps penalized and true-positive errors virtually identical across all three benchmarks.}
\label{fig:cov}
\end{figure}

Table~\ref{tab:main} and Figure~\ref{fig:cov} compare Anneal against four detector-based baselines (WiLoR, HaMeR, WildHands, HaWoR) and three end-to-end video models (ViDiHand, MINT, V-JEPA Hand) across ARCTIC, HOT3D, and EgoStandard. Metrics suffixed with \texttt{-p} penalize every missed hand by substituting a canonical rest-pose hand at the camera origin, measuring coverage and 3D accuracy jointly; unsuffixed metrics reflect accuracy on each method's own detected true positives.

\begin{table}[t]
\centering
\caption{\textbf{Camera-space hand pose across 231 egocentric windows (ARCTIC, HOT3D, EgoStandard).} ViDiHand, MINT, and V-JEPA Hand entries are taken from their published evaluations; ViDiHand's gray HOT3D row uses a different split and its jitter ($^{\dagger}$) is computed at 30~fps (both excluded from ranking). Units: MP/PA in mm, EP in px, GO in deg, CT in m, Jit in mm/frame$^{2}$. Bold denotes best ranked result per column.}
\label{tab:main}
\scriptsize
\setlength{\tabcolsep}{3.2pt}
\resizebox{\textwidth}{!}{%
\begin{tabular}{lrrrrrrrrrrrrrr}
\toprule
 & \multicolumn{3}{c}{\textbf{Detection}} & \multicolumn{4}{c}{\textbf{3D Pose (mm)}} & \multicolumn{6}{c}{\textbf{Orientation \& Position}} & \multicolumn{1}{c}{\textbf{Temp.}} \\
\cmidrule(lr){2-4} \cmidrule(lr){5-8} \cmidrule(lr){9-14}
\textbf{Method} & \textbf{Acc\,$\uparrow$} & \textbf{Rec\,$\uparrow$} & \textbf{F1\,$\uparrow$} & \textbf{MP-p\,$\downarrow$} & \textbf{MP\,$\downarrow$} & \textbf{PA-p\,$\downarrow$} & \textbf{PA\,$\downarrow$} & \textbf{EP-p\,$\downarrow$} & \textbf{EP\,$\downarrow$} & \textbf{GO-p\,$\downarrow$} & \textbf{GO\,$\downarrow$} & \textbf{CT-p\,$\downarrow$} & \textbf{CT\,$\downarrow$} & \textbf{Jit\,$\downarrow$} \\
\midrule
\multicolumn{15}{l}{\textbf{ARCTIC (35 windows)}} \\
\addlinespace[2pt]
WiLoR & 0.878 & 0.933 & 0.964 & 23.19 & \textbf{15.07} & 15.27 & \textbf{6.50} & 71.88 & \textbf{11.25} & 19.65 & \textbf{11.06} & 0.078 & 0.036 & 28.49 \\
HaMeR & 0.843 & 0.961 & 0.946 & 29.54 & 24.90 & 14.94 & 9.54 & 53.09 & 13.66 & 23.55 & 18.45 & 0.086 & 0.060 & 23.67 \\
WildHands & 0.849 & 0.958 & 0.946 & 25.75 & 20.38 & 14.90 & 8.89 & 58.55 & 14.83 & 21.42 & 15.51 & 0.060 & 0.030 & 18.36 \\
HaWoR & 0.867 & 0.928 & 0.961 & 32.71 & 24.98 & 17.38 & 8.36 & 74.47 & 12.29 & 26.10 & 17.45 & 0.083 & 0.040 & 20.49 \\
ViDiHand & 0.997 & 0.999 & 0.999 & 21.67 & --- & 9.82 & --- & \textbf{12.41} & --- & 14.64 & --- & 0.047 & --- & 3.18$^{\dagger}$ \\
MINT & 0.918 & --- & --- & 26.53 & --- & 15.96 & --- & --- & --- & 19.33 & --- & 0.069 & --- & --- \\
V-JEPA Hand & 0.996 & --- & --- & 15.59 & --- & \textbf{6.84} & --- & --- & --- & 12.46 & --- & 0.032 & --- & --- \\
\rowcolor{DexRowOurs} \textbf{Anneal (Ours)} & \textbf{1.000} & \textbf{1.000} & \textbf{1.000} & \textbf{15.33} & 15.33 & 7.78 & 7.78 & 22.02 & 22.02 & \textbf{11.74} & 11.74 & \textbf{0.029} & \textbf{0.029} & \textbf{15.87} \\
\midrule
\multicolumn{15}{l}{\textbf{HOT3D (176 windows)}} \\
\addlinespace[2pt]
WiLoR & 0.778 & 0.870 & 0.926 & 34.61 & 18.76 & 24.38 & 7.01 & 83.51 & 19.16 & 29.36 & 11.53 & 0.105 & 0.043 & 19.15 \\
HaMeR & 0.542 & 0.901 & 0.830 & 65.98 & 58.01 & 22.36 & 9.64 & 55.71 & 13.16 & 47.09 & 35.84 & 0.090 & 0.049 & 20.15 \\
WildHands & 0.193 & 0.453 & 0.425 & 93.44 & 42.15 & 79.74 & 12.01 & 382.41 & 51.69 & 99.09 & 36.15 & 0.319 & 0.102 & 31.19 \\
HaWoR & 0.804 & 0.888 & 0.938 & 29.26 & 15.20 & 21.33 & 6.27 & 62.45 & 8.17 & 24.69 & 9.02 & 0.090 & 0.037 & \textbf{13.37} \\
MINT & 0.945 & --- & --- & 29.93 & --- & 13.66 & --- & --- & --- & 21.10 & --- & 0.196 & --- & --- \\
V-JEPA Hand & 0.971 & --- & --- & \textbf{14.42} & --- & 8.24 & --- & --- & --- & 9.90 & --- & \textbf{0.026} & --- & --- \\
ViDiHand (diff. split) & 0.948 & 0.974 & 0.983 & 21.51 & --- & 11.38 & --- & 14.95 & --- & 15.83 & --- & 0.040 & --- & 3.74$^{\dagger}$ \\
\rowcolor{DexRowOurs} \textbf{Anneal (Ours)} & \textbf{0.992} & \textbf{0.998} & \textbf{0.997} & 15.22 & \textbf{15.00} & \textbf{6.37} & \textbf{6.14} & \textbf{7.90} & \textbf{7.23} & \textbf{8.18} & \textbf{7.94} & 0.035 & \textbf{0.035} & 16.40 \\
\midrule
\multicolumn{15}{l}{\textbf{EgoStandard (20 windows)}} \\
\addlinespace[2pt]
WiLoR & 0.962 & 0.989 & 0.989 & 29.89 & 28.77 & 8.29 & 6.95 & 20.40 & 12.00 & 21.07 & 19.65 & 0.064 & 0.060 & 15.31 \\
HaMeR & 0.816 & 0.999 & 0.908 & 31.82 & 31.71 & 6.50 & 6.35 & 11.48 & 10.50 & 22.23 & 22.06 & 0.067 & 0.066 & 17.47 \\
WildHands & 0.409 & 0.662 & 0.605 & 67.03 & 32.70 & 53.22 & 11.85 & 303.71 & 53.26 & 73.23 & 31.39 & 0.215 & 0.102 & 24.36 \\
HaWoR & 0.968 & 0.984 & 0.990 & 24.90 & 23.19 & 10.30 & 8.35 & 19.97 & 7.34 & 17.32 & 15.02 & 0.055 & 0.049 & 17.30 \\
V-JEPA Hand & --- & --- & --- & 16.97 & --- & 8.01 & --- & --- & --- & 10.60 & --- & 0.045 & --- & --- \\
\rowcolor{DexRowOurs} \textbf{Anneal (Ours)} & \textbf{1.000} & \textbf{1.000} & \textbf{1.000} & \textbf{9.19} & \textbf{9.19} & \textbf{5.05} & \textbf{5.05} & \textbf{5.67} & \textbf{5.67} & \textbf{7.03} & \textbf{7.03} & \textbf{0.021} & \textbf{0.021} & \textbf{13.44} \\
\bottomrule
\end{tabular}
}
\end{table}

The central empirical takeaway is the elimination of detection dropouts. On HOT3D, detector-based methods miss roughly one visible hand every five frames (WiLoR 0.778 Acc, HaWoR 0.804 Acc), nearly doubling their effective 3D error once missed hands are penalized (WiLoR 18.76~$\rightarrow$~34.61~mm; HaWoR 15.20~$\rightarrow$~29.26~mm). Anneal tracks both hands continuously without a frame-level detection gate, achieving 1.000 Acc on ARCTIC and EgoStandard and 0.992 Acc (0.997 F1) on HOT3D. On EgoStandard, Anneal cuts penalized 3D error to 9.19~mm---nearly half of V-JEPA Hand (16.97~mm) and 2.7$\times$ lower than HaWoR (24.90~mm)---while simultaneously achieving the lowest penalized orientation error (GO-p) on all three datasets and the lowest jitter on ARCTIC (15.87) and EgoStandard (13.44). Compared with V-JEPA Hand, which fine-tunes all 607M parameters of a dedicated pose encoder, Anneal attains comparable or superior pose accuracy while training \textasciitilde{}81M pose-branch parameters (\textasciitilde{}0.53\% of the 15.2B backbone) and also producing action language from the same model.

\begin{figure}[t]
\centering
\includegraphics[width=\textwidth]{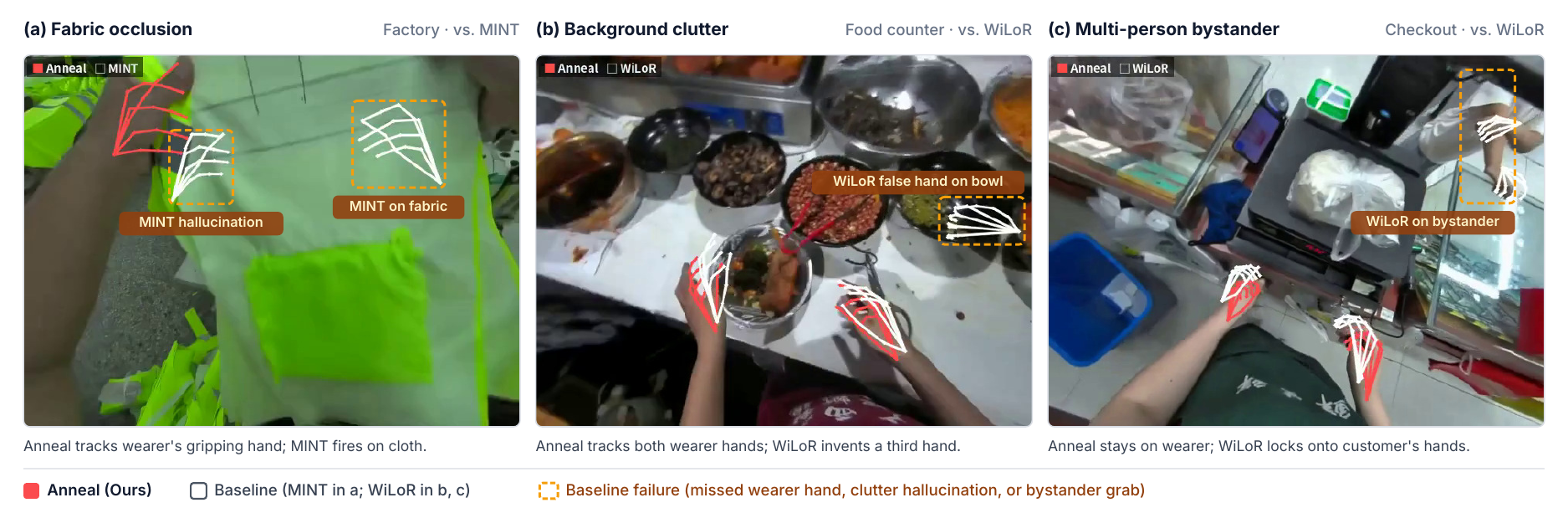}
\caption{\textbf{Qualitative comparison on in-the-wild egocentric video (Anneal in red, baseline in white).} Across uncontrolled factory, food-counter, and checkout footage, whole-clip world-model modeling avoids three signature failure modes of existing hand estimators: (a)~missing an occluded wearer hand while hallucinating hands onto foreground fabric (vs.~MINT), (b)~hallucinating a spurious hand onto cluttered dark cookware (vs.~WiLoR), and (c)~latching onto a bystander's hands across a counter (vs.~WiLoR).}
\label{fig:qual}
\end{figure}

Figure~\ref{fig:qual} illustrates why clip-level world-model adaptation translates into qualitative robustness beyond lab benchmarks. Because Anneal maintains a fixed bimanual wearer stream conditioned on bidirectional whole-clip motion rather than gating on per-frame detections, it stays locked onto the camera wearer's own hands across foreground fabric occlusion, cluttered backgrounds, and multi-person interactions where frame-level detectors and prior video models either miss the wearer or fire on unrelated objects and bystanders.

\subsection{World-Space Camera Trajectory and Hand Pose}

\label{sec:exp-world}

\begin{figure}[t]
\centering
\includegraphics[width=0.96\textwidth]{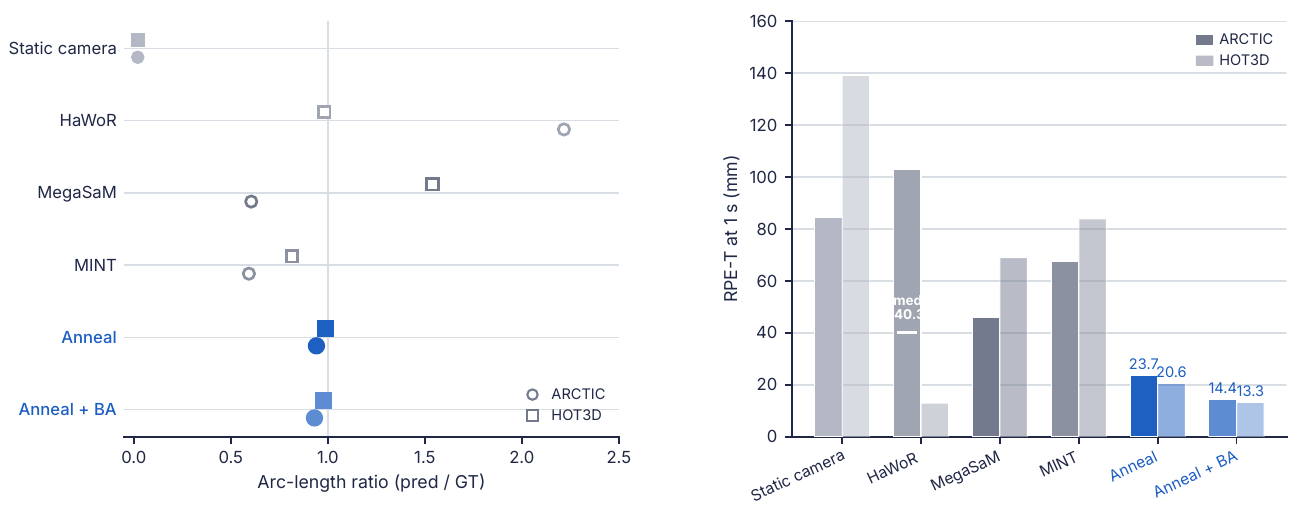}
\caption{\textbf{Native metric scale and camera translation accuracy without external depth models.} Left: predicted-to-ground-truth arc-length ratio (ideal 1.0); Anneal stays close to unity across both domains (0.941 / 0.987) whereas MegaSaM, MINT, and HaWoR exhibit large cross-domain scale swings. Right: 1-second translation RPE before and after KLT bundle adjustment.}
\label{fig:cam}
\end{figure}

Table~\ref{tab:camera}, Table~\ref{tab:world-hand}, and Figure~\ref{fig:cam} evaluate metric camera trajectories and composed world-space hands across the 211 camera-calibrated windows of ARCTIC and HOT3D with \emph{no ground-truth scale fitting}.

\begin{table}[t]
\centering
\caption{\textbf{World-space camera trajectory on 211 windows without scale fitting.} RPE-T (mm) and RPE-R (deg) measure per-window RMSE over 1-second intervals; Arc ratio is predicted over ground-truth path length (1.0 is ideal). $^{\dagger}$~Official HaWoR camera pipeline: hand-masked DROID-SLAM with Metric3D depth scaling.}
\label{tab:camera}
\small
\setlength{\tabcolsep}{7pt}
\begin{tabular}{lrrrrr}
\toprule
 & \multicolumn{2}{c}{\textbf{RPE-T\,$\downarrow$ (mm)}} & \multicolumn{2}{c}{\textbf{RPE-R\,$\downarrow$ (deg)}} & \multicolumn{1}{c}{\textbf{Arc len.}} \\
\cmidrule(lr){2-3} \cmidrule(lr){4-5}
\textbf{Method} & \textbf{mean} & \textbf{med.} & \textbf{mean} & \textbf{med.} & \textbf{ratio\,$\rightarrow$ 1} \\
\midrule
\multicolumn{6}{l}{\textbf{ARCTIC (35 windows)}} \\
\addlinespace[2pt]
Static camera & 84.5 & 81.5 & 16.58 & 16.05 & 0.000 \\
HaWoR$^{\dagger}$ & 102.8 & 40.3 & 1.13 & 0.72 & 2.217 \\
MegaSaM & 46.1 & 45.8 & 1.53 & 1.32 & 0.605 \\
MINT & 67.4 & 65.5 & 2.78 & 2.73 & 0.593 \\
\rowcolor{DexRowOurs} \textbf{Anneal (Ours)} & 23.7 & 21.3 & 2.28 & 2.22 & \textbf{0.941} \\
\rowcolor{DexRowOurs} \textbf{Anneal (Ours) + BA} & \textbf{14.4} & \textbf{10.9} & \textbf{0.56} & \textbf{0.33} & 0.931 \\
\midrule
\multicolumn{6}{l}{\textbf{HOT3D (176 windows)}} \\
\addlinespace[2pt]
Static camera & 139.1 & 130.4 & 21.72 & 19.22 & 0.000 \\
HaWoR$^{\dagger}$ & \textbf{13.0} & \textbf{9.7} & \textbf{0.42} & 0.18 & 0.981 \\
MegaSaM & 69.0 & 54.3 & 0.43 & \textbf{0.14} & 1.539 \\
MINT & 83.9 & 77.1 & 5.03 & 3.71 & 0.815 \\
\rowcolor{DexRowOurs} \textbf{Anneal (Ours)} & 20.6 & 17.7 & 1.81 & 1.54 & \textbf{0.987} \\
\rowcolor{DexRowOurs} \textbf{Anneal (Ours) + BA} & 13.3 & 9.8 & 0.60 & 0.32 & 0.976 \\
\bottomrule
\end{tabular}
\end{table}

\begin{table}[t]
\centering
\caption{\textbf{World-space 3D hand pose on the 211 camera-calibrated windows (track-equal aggregation).} W aligns predicted and ground-truth 21-joint skeletons on the first evaluated frame; WA aligns across all frames; RTE (\%) normalizes WA wrist error by maximum ground-truth wrist displacement.}
\label{tab:world-hand}
\small
\setlength{\tabcolsep}{10pt}
\begin{tabular}{lrrr}
\toprule
\textbf{Method} & \textbf{W\,$\downarrow$ (mm)} & \textbf{WA\,$\downarrow$ (mm)} & \textbf{RTE\,$\downarrow$ (\%)} \\
\midrule
\multicolumn{4}{l}{\textbf{ARCTIC (70 common tracks)}} \\
\addlinespace[2pt]
WiLoR + SLAM & 109.4 & 67.7 & 28.47 \\
HaMeR + SLAM & 146.1 & 75.1 & 30.83 \\
HaWoR & 110.3 & 67.9 & 29.34 \\
\rowcolor{DexRowOurs} \textbf{Anneal (Ours)} & 105.2 & 53.5 & 16.98 \\
\rowcolor{DexRowOurs} \textbf{Anneal (Ours) + BA} & \textbf{58.0} & \textbf{24.8} & \textbf{7.54} \\
\midrule
\multicolumn{4}{l}{\textbf{HOT3D (346 common tracks)}} \\
\addlinespace[2pt]
WiLoR + SLAM & 79.2 & 32.7 & 9.65 \\
HaMeR + SLAM & 170.9 & 44.9 & 14.62 \\
HaWoR & \textbf{54.6} & 25.9 & 7.35 \\
\rowcolor{DexRowOurs} \textbf{Anneal (Ours)} & 83.2 & 37.5 & 10.77 \\
\rowcolor{DexRowOurs} \textbf{Anneal (Ours) + BA} & 60.6 & \textbf{24.0} & \textbf{6.12} \\
\bottomrule
\end{tabular}
\end{table}

Jointly regressing camera ego-motion and hand poses inside one action vector yields consistent metric scale across distinct capture rigs without any external depth network: Anneal's raw arc-length ratios reach \textbf{0.941} on ARCTIC and \textbf{0.987} on HOT3D, whereas MegaSaM swings from 0.605 to 1.539 and HaWoR inflates ARCTIC trajectories to 2.217 when its SLAM+depth stage fails locally. Even \emph{before} bundle adjustment, Anneal's raw world-space hand predictions on ARCTIC (105.2~mm W, 53.5~mm WA, 16.98\% RTE) already outperform all SLAM-based baselines (HaWoR 110.3 / 67.9 / 29.34\%). Adding lightweight KLT visual bundle adjustment initialized from Anneal's metric trajectory cuts ARCTIC RPE-T to \textbf{14.4~mm} (RPE-R \textbf{0.56$^{\circ}$}) and world-space hand error to \textbf{58.0 / 24.8~mm} (7.54\% RTE), while on HOT3D Anneal+BA matches HaWoR on camera RPE (13.3 vs. 13.0~mm) and attains the lowest WA-MPJPE (\textbf{24.0~mm}) and RTE (\textbf{6.12\%}).

\subsection{Action Language Quality and End-to-End Throughput}

\label{sec:exp-lang}

\medskip\noindent\textbf{Why existing action-language benchmarks fall short.}\enspace Standard video-captioning and temporal-segmentation benchmarks are poorly aligned with the requirements of a dexterous manipulation data engine for three reasons. First, matching predicted timelines against a single human-annotated transcript induces a \emph{reference-granularity penalty}: manipulation is hierarchically decomposable, so a model that accurately breaks a coarse step into actionable per-hand sub-actions is penalized simply for disagreeing with one annotator's split. Second, text-overlap and single-stream metrics are blind to bimanual coordination and autoregressive temporal failures---they cannot verify whether declared left- and right-hand transition boundaries align with physical contact in the video, nor can they reliably catch \emph{action lock} (repeating a stale action label long after the hand has moved on) or omitted transitions. Third, collecting exhaustive, timestamped dual-hand ground truth across diverse real-world domains does not scale and exhibits substantial inter-annotator boundary disagreement.

\medskip\noindent\textbf{AnnealBench: reference-free visual verification.}\enspace To resolve these limitations, we introduce \textbf{AnnealBench}, a model-agnostic, ground-truth-free benchmark that scores predicted timelines directly against the egocentric video. Taking only the video and the candidate timeline text, a vision-language judge (MiniMax-M3) performs multi-vote visual verification on sampled frames across \textbf{eight dimensions} organized into three core requirements (exact weights and voting protocol in Appendix~\ref{app:d3}):

\begin{itemize}
\item \textbf{Temporal fidelity:} \emph{anti-lock / non-staleness} separates genuine sustained manipulation from stale label repetition; \emph{marked transition precision} checks declared hand-action switches against paired video frames; and \emph{missed transition recall} catches real physical switches omitted from the timeline.
\item \textbf{Visual and semantic grounding:} \emph{temporal coverage} tracks how completely active manipulation is covered; \emph{physical state consistency} checks declared object and hand states against RGB evidence; \emph{description specificity} rewards concrete object naming over generic summaries; and \emph{entity grounding} verifies that referenced objects appear in the scene.
\item \textbf{Structural validity:} \emph{format and termination} enforces monotonic intervals, valid dual-hand syntax, and clean sequence endings.
\end{itemize}

\begin{figure}[t]
\centering
\includegraphics[width=0.92\textwidth]{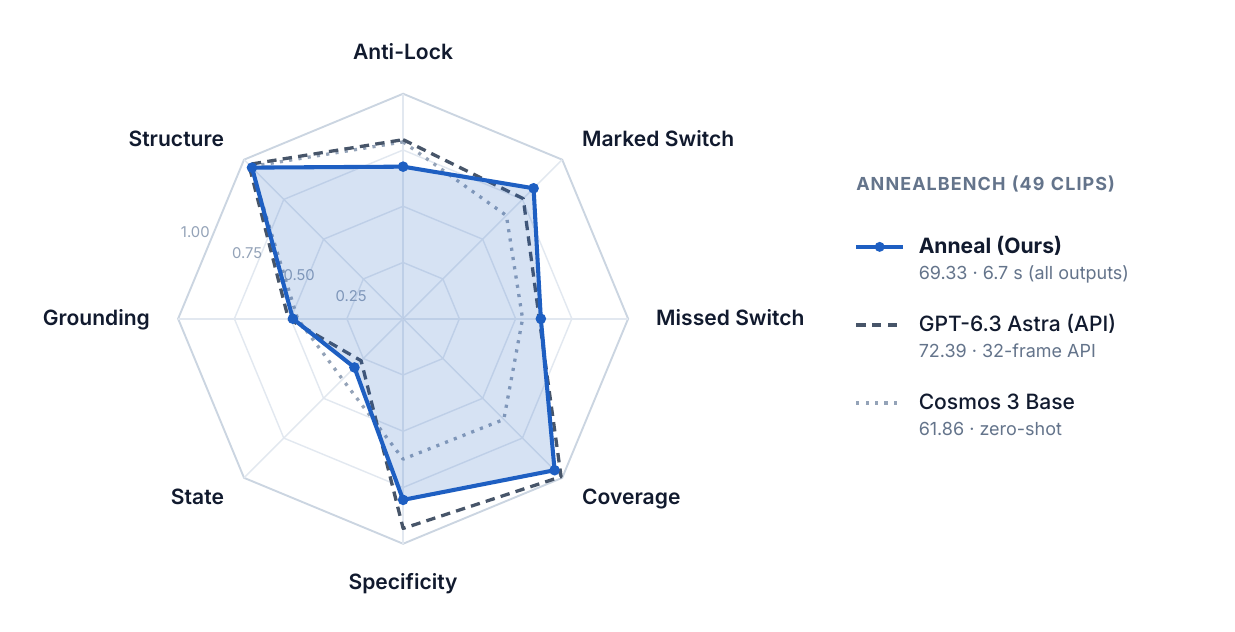}
\caption{\textbf{AnnealBench eight-dimension profile across 49 egocentric manipulation clips.} Domain adaptation transforms unadapted Cosmos~3 Base (61.86) into a dense, reliable bimanual annotator (69.33), closing most of the gap to proprietary GPT-6.3 Astra (72.39) while achieving the highest marked- and missed-transition scores.}
\label{fig:bench}
\end{figure}

\begin{figure}[t]
\centering
\includegraphics[width=0.90\textwidth]{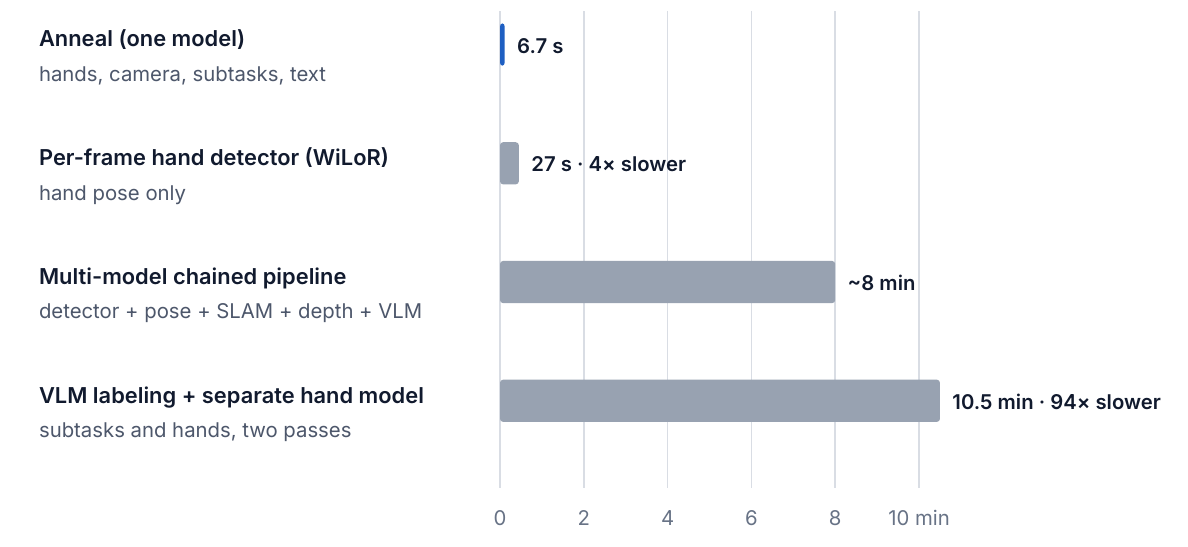}
\caption{\textbf{End-to-end wall-clock latency per 16-second egocentric clip.} Amortizing backbone computation across 240 frames returns bimanual 3D hand pose, metric camera trajectory, and structured dual-hand action language in 6.7~s on a single GPU, compared with minutes for multi-model chained pipelines.}
\label{fig:throughput}
\end{figure}

Because scoring operates purely on text outputs against raw video, any annotator---proprietary VLM, open-source video model, or human labeler---is evaluated under the same protocol, cleanly separating accurate bimanual annotations from degenerate action-lock and omission failures. AnnealBench and its evaluation API will be released open source under the MIT license. Table~\ref{tab:bench} and Figures~\ref{fig:bench}--\ref{fig:throughput} summarize cross-model action-language quality across 49 egocentric manipulation clips and end-to-end annotation throughput.

\begin{table}[t]
\centering
\caption{\textbf{Action language evaluation on AnnealBench (49 egocentric manipulation clips).} All models are prompted with the same dual-slot bimanual timeline format and verified visually across eight dimensions (MiniMax-M3 judge, 7-vote median; higher is better). Bold denotes best per column.}
\label{tab:bench}
\footnotesize
\setlength{\tabcolsep}{4.2pt}
\resizebox{\textwidth}{!}{%
\begin{tabular}{lrrrrrrrrr}
\toprule
 &  & \multicolumn{3}{c}{\textbf{Temporal Fidelity}} & \multicolumn{4}{c}{\textbf{Visual \& Semantic Grounding}} & \multicolumn{1}{c}{\textbf{Syntax}} \\
\cmidrule(lr){3-5} \cmidrule(lr){6-9}
\textbf{Method} & \textbf{Total\,$\uparrow$} & \textbf{Lock} & \textbf{Marked Sw.} & \textbf{Missed Sw.} & \textbf{Cov.} & \textbf{State} & \textbf{Spec.} & \textbf{Ground.} & \textbf{Struct.} \\
\midrule
GPT-6.3 Astra (API)* & \textbf{72.39} & \textbf{0.796} & 0.755 & 0.605 & \textbf{0.993} & 0.264 & \textbf{0.932} & \textbf{0.510} & \textbf{0.970} \\
\rowcolor{DexRowOurs} \textbf{Anneal (Ours)} & 69.33 & 0.676 & \textbf{0.820} & \textbf{0.612} & 0.952 & 0.306 & 0.805 & 0.490 & 0.950 \\
Cosmos~3 Base (zero-shot) & 61.86 & 0.786 & 0.649 & 0.531 & 0.633 & \textbf{0.381} & 0.624 & 0.469 & 0.957 \\
\bottomrule
\end{tabular}
}
\vspace{4pt}
\parbox{\linewidth}{\footnotesize\color{DexInkSixty} *GPT-6.3 Astra receives 32 uniformly sampled frames (2~fps) via API under the same prompt, whereas Anneal processes 6~fps video natively and simultaneously outputs 3D hand poses and metric camera trajectories in 6.7~s on one GPU. Run-to-run judge variance is \textasciitilde{}$\pm$4.4~points.}
\end{table}

Across the 49-clip AnnealBench evaluation, \textbf{Anneal reaches 69.33 overall}, outperforming the unadapted \textbf{Cosmos~3 Base} backbone (61.86) by \textbf{+7.47 points} and performing comparably to proprietary \textbf{GPT-6.3 Astra} (72.39, within the judge's $\pm$4.4-point variance band). The per-dimension breakdown (Figure~\ref{fig:bench}) clarifies where adaptation matters most. Without action-language adaptation, Cosmos~3 Base struggles to sustain dense dual-slot timelines over full manipulation clips, causing temporal coverage (0.633) and description specificity (0.624) to collapse; lightweight PEFT lifts coverage to \textbf{0.952} (+0.319), specificity to \textbf{0.805} (+0.181), and marked-transition precision from 0.649 to \textbf{0.820}. Compared with GPT-6.3 Astra, Anneal achieves the highest scores on both transition metrics (\textbf{0.820} vs. 0.755 marked switches; \textbf{0.612} vs. 0.605 missed switches) and stronger physical state consistency (\textbf{0.306} vs. 0.264)---reflecting native 6~fps video conditioning alongside explicit per-hand timelines that name concrete objects (e.g., \emph{"right hand places the blue teapot on the tray"}) rather than generic scene summaries. Crucially, Anneal delivers these timelines \emph{together} with bimanual 3D hands and metric camera trajectories in a median of \textbf{6.7~s} per 16-second clip on a single GPU (0.81~s neural forward pass, \textasciitilde{}20~video hours per GPU-hour), compared with 27~s for a per-frame hand detector alone and 8--10.5~minutes for multi-model chained or VLM-plus-hand pipelines (Figure~\ref{fig:throughput}).

\subsection{Design Ablations: Joint Adapter Training and Visual Token Budget}

\label{sec:exp-ablation}

\medskip\noindent\textbf{Joint versus post-hoc adapter training.}\enspace Table~\ref{tab:joint} directly tests adapter composition strategies on our five-domain 100-clip diagnostic benchmark under an identical monocular deterministic-zero single-forward $x_{0}$ protocol. Starting from a converged pose model (12.01~mm macro RR21 / 21.54~mm macro wrist), substituting a separately trained language adapter into UND severely degrades absolute 3D placement: macro wrist error jumps from 21.54~mm to 38.19~mm, driven by a 3.3$\times$ surge on ARCTIC (24.59~$\rightarrow$~80.18~mm) as the median predicted-to-ground-truth depth ratio contracts from 0.983 to 0.860. Restricting the swapped adapter to attention projections alone leaves most of the drift intact (32.34~mm macro wrist), proving that the root cause is the shifted UND K/V conditioning distribution rather than MLP capacity alone. Sequential freeze-and-readapt recovers wrist placement (21.89~mm) only by freezing language. By contrast, \textbf{simultaneous AR+DM co-training} eliminates post-hoc swap drift while keeping both towers live: at matched training maturity, simultaneous live weights reach 11.97~mm RR21 (22.61~mm wrist) and continue improving to 21.11~mm live wrist under extended training, while applying EMA to the pose branch attains the lowest macro root-relative error (\textbf{11.89~mm RR21}, 21.88~mm wrist) alongside full dual-slot language generation.

\begin{table}[t]
\centering
\caption{\textbf{Simultaneous AR+DM co-training versus post-hoc and sequential adapter composition.} Evaluated on the five-domain monocular diagnostic panel (100 clips across ARCTIC, HOT3D, EgoStandard, EgoPro, and in-the-wild industrial footage; deterministic zero-query single-forward $x_{0}$ readout). RR21 is root-relative 21-joint error; Wrist is camera-space absolute wrist translation error.}
\label{tab:joint}
\footnotesize
\setlength{\tabcolsep}{5pt}
\resizebox{\textwidth}{!}{%
\begin{tabular}{llrrrr}
\toprule
\textbf{Adaptation Regime} & \textbf{Shared UND State} & \textbf{Live AR} & \textbf{RR21\,$\downarrow$ (mm)} & \textbf{Wrist\,$\downarrow$ (mm)} & \textbf{ARCTIC Wrist\,$\downarrow$ (mm)} \\
\midrule
Pose-only baseline & Training-matched UND & No & 12.01 & 21.54 & 24.59 \\
Zero-step swap (attn+MLP) & Separately trained AR adapter & Yes & 12.34 & 38.19 & 80.18 \\
Zero-step swap (attn-only) & AR attention subset only & Partial & 12.31 & 32.34 & --- \\
Sequential freeze \& re-adapt & Frozen AR UND; re-adapted GEN & Frozen & 11.98 & 21.89 & 27.49 \\
\rowcolor{DexRowOurs} \textbf{Simultaneous AR+DM (Live, 12k)} & Co-trained shared UND (12k budget) & \textbf{Yes} & 11.97 & 22.61 & 26.69 \\
\rowcolor{DexRowOurs} \textbf{Simultaneous AR+DM (Live, 18k)} & Co-trained shared UND (18k budget) & \textbf{Yes} & 12.07 & \textbf{21.11} & \textbf{23.17} \\
\rowcolor{DexRowOurs} \textbf{Simultaneous AR+DM (EMA Pose)} & Co-trained UND + EMA pose branch & \textbf{Yes} & \textbf{11.89} & 21.88 & 23.17* \\
\bottomrule
\end{tabular}
}
\vspace{4pt}
\parbox{\linewidth}{\footnotesize\color{DexInkSixty} *ARCTIC wrist shown for the paired live checkpoint; EMA pose macro (11.89~mm RR21 / 21.88~mm wrist) reflects 500-step DCP exponential moving averaging on the same five-domain protocol.}
\end{table}

\medskip\noindent\textbf{Spatiotemporal visual token allocation at 6~fps.}\enspace Moving action language from 2~fps to 6~fps improves temporal responsiveness to fast manipulation transitions, yet under a 12,288-token visual cap it shrinks each frame to 576$\times$416 and degrades fine object text readability. A controlled three-input OCR probe comparing full downsampled frames (\textbf{F}), enlarged post-downsampling crops (\textbf{L}), and same-frame native-resolution crops (\textbf{C}) confirms that the bottleneck is input spatial resolution rather than fine-tuning forgetting: across both base and fine-tuned models, exact-match accuracy jumps from \textbf{3/8} on full downsampled frames (61.9\% CER) to \textbf{4/8} on enlarged downsampled crops (23.8\% CER) and \textbf{7/8} on native crops (4.8\% CER).

\begin{table}[t]
\centering
\caption{\textbf{Visual token budget sweep at 6~fps $\times$ 16~s (97 frames, 1$\times$ 72~GiB GPU).} Increasing the visual token cap from 12,288 to \textbf{18,432} (704$\times$544 per frame) captures all full-frame OCR gains at 1.63$\times$ step cost with 38.5\% memory headroom; larger budgets yield diminishing returns before exhausting memory.}
\label{tab:tokens}
\footnotesize
\setlength{\tabcolsep}{4.5pt}
\resizebox{\textwidth}{!}{%
\begin{tabular}{lcccccc}
\toprule
\textbf{Visual Token Cap} & \textbf{Frame W$\times$H} & \textbf{Anchor OCR EM (CER)} & \textbf{Fresh OCR EM (CER)} & \textbf{Peak Reserved} & \textbf{Headroom} & \textbf{Step Time} \\
\midrule
12,288 & 576$\times$416 & 2/6 (32.4\%) & 3/8 (61.9\%) & 35.4~GiB & 51.3\% & 1.00$\times$ \\
\rowcolor{DexRowOurs} \textbf{18,432 (Selected)} & \textbf{704$\times$544} & \textbf{5/6 (2.7\%)} & \textbf{4/8 (38.1\%)} & \textbf{44.8~GiB} & \textbf{38.5\%} & \textbf{1.63$\times$} \\
24,576 & 832$\times$608 & 5/6 (2.7\%) & 4/8 (42.9\%) & 51.3~GiB & 29.5\% & 2.26$\times$ \\
30,720 & 896$\times$704 & 4/6 (13.5\%) & 4/8 (42.9\%) & 59.0~GiB & 19.0\% & 2.90$\times$ \\
36,864 & 992$\times$768 & 5/6 (2.7\%) & 4/8 (47.6\%) & 66.1~GiB & 9.3\% & 3.69$\times$ \\
49,152 & 1152$\times$864 & 5/6 (10.8\%) & 4/8 (42.9\%) & OOM & --- & OOM \\
\bottomrule
\end{tabular}
}
\end{table}

Table~\ref{tab:tokens} sweeps six visual token caps while holding 6~fps and 16~s windows fixed. \textbf{18,432 tokens} (704$\times$544 per frame) forms a crisp Pareto knee: anchor OCR error falls from 32.4\% to 2.7\% (5/6 exact match) and fresh-target CER drops from 61.9\% to 38.1\% at 1.63$\times$ step time and 38.5\% VRAM headroom, whereas higher global budgets fail to recover sub-5\%-width micro-labels while approaching OOM. This 6~fps / 18,432-token configuration therefore serves as our default language operating point, pairing temporal responsiveness to rapid hand transitions with clean object-label legibility and reliable dual-slot parsing.

\subsection{Data Scaling to 20,000 Hours}

\label{sec:exp-scaling}

\begin{figure}[t]
\centering
\includegraphics[width=0.94\textwidth]{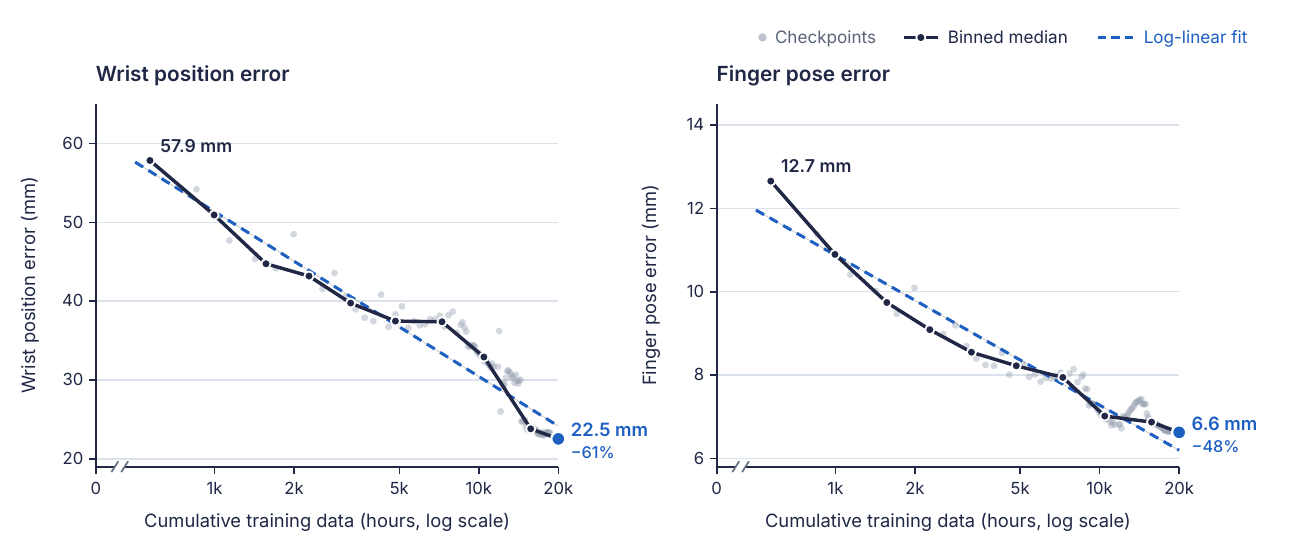}
\caption{\textbf{Log-linear error reduction across 20,000 hours of egocentric training video.} On held-out egocentric evaluation sets, wrist position error drops 61\% (57.9~$\rightarrow$~22.5~mm) and root-relative finger pose error drops 48\% (12.7~$\rightarrow$~6.6~mm) along clean log-linear fits, with neither metric showing saturation at 20,000~hours.}
\label{fig:scaling}
\end{figure}

To verify that unified world-model annotation continues to benefit from additional supervision rather than hitting an early architectural ceiling, Figure~\ref{fig:scaling} tracks held-out 3D hand accuracy across cumulative training hours. Between initial adaptation and 20,000~hours of egocentric video, absolute wrist position error falls by \textbf{61\%} (57.9~mm to 22.5~mm) and root-relative finger articulation error falls by \textbf{48\%} (12.7~mm to 6.6~mm). Both curves follow tight log-linear trends without flattening at 20,000~hours, indicating that inverse-dynamics adaptation of a frozen video world model retains substantial capacity to absorb further high-quality egocentric data.

%%%%%%%%%%%%%%%%%%%%%%%%%%%%%%%%%%%%%%%%%%%%%%%%%%%%%%%%%%%%%%%%%%%%%%%%%%%%%%%%
\section{Conclusion, Roadmap, and Limitations}

\label{sec:conclusion}

Anneal demonstrates that parameter-efficient adaptation of a single frozen Cosmos~3 world model can unify the full egocentric annotation stack---bimanual 3D hand poses, metric-scale head-camera trajectories, and structured per-hand action language---on one shared timeline. Processing full 16-second clips amortizes a 15.2B backbone into 6.7~s single-GPU throughput via deterministic single-forward readout, while bidirectional temporal context and pretrained world priors provide implicit infilling and robustness against occlusion and misdetection without any hand detector. Paired with an explicit dual-slot bimanual language grammar evaluated on our proposed AnnealBench, joint adapter training across both towers, and optional metric-initialized KLT bundle adjustment, Anneal replaces fragmented multi-model pipelines with a single engine that scales log-linearly to 20,000~hours of egocentric footage.

Within DexGEM's broader embodied foundation roadmap, Anneal serves as the first stage of a unified world-action architecture built on one shared backbone and action space: (1)~converting human egocentric video into metric action-language trajectories (Anneal), (2)~training in-context and language-conditioned dexterous policies in the exact same action space, (3)~generating egocentric visual rollouts conditioned on candidate hand trajectories, and (4)~closing the loop into a joint world-action model.

\subsection{Limitations and Open Directions}

Four architectural trade-offs point directly to productive next steps:

\begin{itemize}
\item \textbf{Sub-5\% fine spatial detail under global token budgets.} While 18,432 visual tokens at 6~fps capture full-frame manipulation context and medium-sized text cleanly, reading tiny sub-5\%-width labels or micro-components favors on-demand native-resolution ROI readout rather than further inflating global per-frame token counts.
\item \textbf{Cross-window long-horizon memory.} Operating on 16-second windows maximizes throughput and bidirectional local precision; extending entity identity and task-level state persistence across multi-minute recordings currently relies on overlapping window stitching (Appendix~\ref{app:c3}) and motivates recurrent or key-value-cached cross-window memory.
\item \textbf{Asymmetric bimanual attribution under monocular occlusion.} When one hand drives an interaction while the opposite hand rests near the frame boundary or behind an object, attributing fine-grained left/right roles and suppressing spurious descriptions of idle hands remains more challenging than recognizing global activities and manipulated objects.
\item \textbf{Deeper bidirectional geometry--language coupling.} Anneal leverages the pretrained one-way UND$\rightarrow$GEN K/V bridge alongside two-timescale (EMA pose + live language) deployment weights; exploring bidirectional geometry-to-language conditioning---so predicted 3D contact geometry directly informs action boundaries and hand attribution---remains an exciting direction.
\end{itemize}

%%%%%%%%%%%%%%%%%%%%%%%%%%%%%%%%%%%%%%%%%%%%%%%%%%%%%%%%%%%%%%%%%%%%%%%%%%%%%%%%
\bibliographystyle{abbrvnat}
\bibliography{references}

\begin{thebibliography}{38}
\providecommand{\natexlab}[1]{#1}
\providecommand{\url}[1]{\texttt{#1}}
\expandafter\ifx\csname urlstyle\endcsname\relax
  \providecommand{\doi}[1]{doi: #1}\else
  \providecommand{\doi}{doi: \begingroup \urlstyle{rm}\Url}\fi

\bibitem[Agarwal et~al.(2026)Agarwal, Ali, Allen, Antolini, Aubame, Azzolini,
  Bai, Bala, Balaji, Bapst, et~al.]{agarwal2026cosmos}
N.~Agarwal, A.~Ali, J.~Allen, M.~Antolini, A.~Aubame, A.~Azzolini, J.~Bai,
  M.~Bala, Y.~Balaji, J.~Bapst, et~al.
\newblock {Cosmos 3}: Omnimodal world models for physical ai.
\newblock \emph{arXiv preprint arXiv:2606.02800}, 2026.

\bibitem[Azzolini et~al.(2025)Azzolini, Bai, Brandon, Cao, Chattopadhyay, Chen,
  Chu, Cui, Diamond, Ding, et~al.]{azzolini2025cosmos}
A.~Azzolini, J.~Bai, H.~Brandon, J.~Cao, P.~Chattopadhyay, H.~Chen, J.~Chu,
  Y.~Cui, J.~Diamond, Y.~Ding, et~al.
\newblock Cosmos-reason1: From physical common sense to embodied reasoning.
\newblock \emph{arXiv preprint arXiv:2503.15558}, 2025.

\bibitem[Bai et~al.(2025)Bai, Cai, Chen, Chen, Chen, Cheng, Deng, Ding, Gao,
  Ge, et~al.]{bai2025qwen3}
S.~Bai, Y.~Cai, R.~Chen, K.~Chen, X.~Chen, Z.~Cheng, L.~Deng, W.~Ding, C.~Gao,
  C.~Ge, et~al.
\newblock Qwen3-vl technical report.
\newblock \emph{arXiv preprint arXiv:2511.21631}, 2025.

\bibitem[Banerjee et~al.(2025)Banerjee, Shkodrani, Moulon, Hampali, Han, Zhang,
  Zhang, Fountain, Miller, Basol, et~al.]{banerjee2025hot3d}
P.~Banerjee, S.~Shkodrani, P.~Moulon, S.~Hampali, S.~Han, F.~Zhang, L.~Zhang,
  J.~Fountain, E.~Miller, S.~Basol, et~al.
\newblock Hot3d: Hand and object tracking in 3d from egocentric multi-view
  videos.
\newblock In \emph{2025 IEEE/CVF Conference on Computer Vision and Pattern
  Recognition (CVPR)}, pages 7061--7071. IEEE, 2025.

\bibitem[Fan et~al.(2023)Fan, Taheri, Tzionas, Kocabas, Kaufmann, Black, and
  Hilliges]{fan2023arctic}
Z.~Fan, O.~Taheri, D.~Tzionas, M.~Kocabas, M.~Kaufmann, M.~J. Black, and
  O.~Hilliges.
\newblock {ARCTIC}: A dataset for dexterous bimanual hand-object manipulation.
\newblock In \emph{2023 IEEE/CVF Conference on Computer Vision and Pattern
  Recognition (CVPR)}, pages 12943--12954. IEEE, 2023.

\bibitem[Fangyuan et~al.(2026)Fangyuan, Zhang, Cai, Peng, Li, Zheng, Wang,
  Zhang, Wu, Xie, et~al.]{fangyuan2026world2motion}
T.~Fangyuan, X.~Zhang, Y.~Cai, Y.~Peng, K.~Li, B.~Zheng, Z.~Wang, K.~Zhang,
  E.~Wu, H.~Xie, et~al.
\newblock {World2Motion}: Turning video world models into {3D} human motion
  generators.
\newblock \emph{arXiv preprint arXiv:2609.37004}, 2026.

\bibitem[Farha and Gall(2019)]{farha2019ms}
Y.~A. Farha and J.~Gall.
\newblock Ms-tcn: Multi-stage temporal convolutional network for action
  segmentation.
\newblock In \emph{Proceedings of the IEEE/CVF conference on computer vision
  and pattern recognition}, pages 3575--3584, 2019.

\bibitem[Kim et~al.(2026)Kim, Gao, Lin, Lin, Ge, Lam, Liang, Song, Liu, Finn,
  et~al.]{kim2026cosmos}
M.~J. Kim, Y.~Gao, T.-Y. Lin, Y.-C. Lin, Y.~Ge, G.~Lam, P.~Liang, S.~Song,
  M.-Y. Liu, C.~Finn, et~al.
\newblock Cosmos policy: Fine-tuning video models for visuomotor control and
  planning.
\newblock \emph{arXiv preprint arXiv:2601.16163}, 2026.

\bibitem[Krishna et~al.(2017)Krishna, Hata, Ren, Fei-Fei, and
  Carlos~Niebles]{krishna2017dense}
R.~Krishna, K.~Hata, F.~Ren, L.~Fei-Fei, and J.~Carlos~Niebles.
\newblock Dense-captioning events in videos.
\newblock In \emph{Proceedings of the IEEE international conference on computer
  vision}, pages 706--715, 2017.

\bibitem[Leng et~al.(2026)Leng, Man, Li, Wang, Zhang, Punamiya, Patki, Zheng,
  Cao, Yu, et~al.]{leng2026flora}
S.~Leng, Y.~Man, Z.~Li, J.~Wang, Y.~Zhang, R.~Punamiya, S.~Patki, K.~Zheng,
  Z.-a. Cao, Z.~Yu, et~al.
\newblock {FLORA}: An open model suite for scaling robotics data engines.
\newblock \emph{arXiv preprint arXiv:2610.31779}, 2026.

\bibitem[Li et~al.(2026{\natexlab{a}})Li, Deng, Liang, Luo, Zhou, Yao, Zeng,
  Feng, Liang, Xu, et~al.]{li2026scalable}
Q.~Li, Y.~Deng, Y.~Liang, L.~Luo, L.~Zhou, C.~Yao, L.~Zeng, Z.~Feng, H.~Liang,
  S.~Xu, et~al.
\newblock Scalable vision-language-action model pretraining for robotic
  manipulation with real-life human activity videos.
\newblock In \emph{2026 IEEE International Conference on Robotics and
  Automation (ICRA)}, pages 6303--6310. IEEE, 2026{\natexlab{a}}.

\bibitem[Li et~al.(2026{\natexlab{b}})Li, Li, Deng, Xu, Yang, and Guo]{li2026v}
R.~Li, Q.~Li, Y.~Deng, S.~Xu, J.~Yang, and B.~Guo.
\newblock {V-JEPA} hand: Simple, accurate and fast {3D} hand and camera
  trajectory recovery from egocentric videos.
\newblock \emph{arXiv preprint arXiv:2610.26780}, 2026{\natexlab{b}}.

\bibitem[Li et~al.(2026{\natexlab{c}})Li, Yang, Miao, Zhu, Chen, Guan, Wu,
  Zhan, Sun, Huang, et~al.]{li2026open}
Z.~Li, B.~Yang, C.~Miao, K.~Zhu, H.~Chen, Q.~Guan, Z.~Wu, W.~Zhan, Y.~Sun,
  Z.~Huang, et~al.
\newblock {Open-AoE}: An open egocentric manipulation dataset and toolchain for
  embodied learning.
\newblock \emph{arXiv preprint arXiv:2607.14183}, 2026{\natexlab{c}}.

\bibitem[Liang et~al.(2024)Liang, Yu, Luo, Iyer, Dong, Zhou, Ghosh, Lewis, Yih,
  Zettlemoyer, et~al.]{liang2024mixture}
W.~Liang, L.~Yu, L.~Luo, S.~Iyer, N.~Dong, C.~Zhou, G.~Ghosh, M.~Lewis, W.-t.
  Yih, L.~Zettlemoyer, et~al.
\newblock Mixture-of-transformers: A sparse and scalable architecture for
  multi-modal foundation models.
\newblock \emph{arXiv preprint arXiv:2411.04996}, 2024.

\bibitem[{Lightwheel}(2026)]{lightwheel2026egosuite}
{Lightwheel}.
\newblock {EgoSuite-Open100K}: A fully annotated open egocentric human dataset.
\newblock
  \url{https://huggingface.co/collections/LightwheelAI/egosuite-open100k}, Aug.
  2026.
\newblock Dataset.

\bibitem[Liu et~al.(2022{\natexlab{a}})Liu, Gong, and Liu]{liu2022flow}
X.~Liu, C.~Gong, and Q.~Liu.
\newblock Flow straight and fast: Learning to generate and transfer data with
  rectified flow.
\newblock \emph{arXiv preprint arXiv:2209.03003}, 2022{\natexlab{a}}.

\bibitem[Liu et~al.(2022{\natexlab{b}})Liu, Liu, Jiang, Lyu, Wan, Shen, Liang,
  Fu, Wang, and Yi]{liu2022hoi4d}
Y.~Liu, Y.~Liu, C.~Jiang, K.~Lyu, W.~Wan, H.~Shen, B.~Liang, Z.~Fu, H.~Wang,
  and L.~Yi.
\newblock Hoi4d: A 4d egocentric dataset for category-level human-object
  interaction.
\newblock In \emph{2022 IEEE/CVF Conference on Computer Vision and Pattern
  Recognition (CVPR)}, pages 20981--20990. IEEE, 2022{\natexlab{b}}.

\bibitem[Liu et~al.(2026)Liu, Wang, Li, Zhao, Cai, Jin, Liu, Liu, Huang, Pan,
  et~al.]{liu2026ace}
Y.~Liu, X.~Wang, H.~Li, G.~Zhao, K.~Cai, C.~Jin, C.~Liu, J.~Liu, S.~Huang,
  X.~Pan, et~al.
\newblock {ACE-Ego-Hand}: Repurposing video diffusion models for
  occlusion-robust egocentric {3D} hand motion recovery.
\newblock \emph{arXiv preprint arXiv:2608.20308}, 2026.

\bibitem[{Macrodata
  Labs}(2026)]{macrodata2026_segmenting_robot_video_into_actionable_subtasks}
{Macrodata Labs}.
\newblock Segmenting robot video into actionable subtasks, 2026.
\newblock URL \url{https://macrodata.co/blog/annotating-robot-video-subtasks}.

\bibitem[Moon et~al.(2026)Moon, Jeon, Kim, Joo, and Shin]{moon2026rlhnd}
S.~Moon, S.~Jeon, S.~Kim, H.~Joo, and J.~Shin.
\newblock {RLHND}: Video foundation models as physically grounded hand trackers
  for robot learning.
\newblock \emph{arXiv preprint arXiv:2610.09455}, 2026.

\bibitem[Pavlakos et~al.(2024)Pavlakos, Shan, Radosavovic, Kanazawa, Fouhey,
  and Malik]{pavlakos2024reconstructing}
G.~Pavlakos, D.~Shan, I.~Radosavovic, A.~Kanazawa, D.~Fouhey, and J.~Malik.
\newblock Reconstructing hands in 3d with transformers.
\newblock In \emph{2024 IEEE/CVF Conference on Computer Vision and Pattern
  Recognition (CVPR)}, pages 9826--9836. IEEE, 2024.

\bibitem[{Physical Intelligence} et~al.(2025){Physical Intelligence}, Black,
  Brown, Darpinian, Dhabalia, Driess, Esmail, Equi, Finn, Fusai,
  et~al.]{intelligence2025pi_}
{Physical Intelligence}, K.~Black, N.~Brown, J.~Darpinian, K.~Dhabalia,
  D.~Driess, A.~Esmail, M.~Equi, C.~Finn, N.~Fusai, et~al.
\newblock {$\pi_{0.5}$}: a vision-language-action model with open-world
  generalization.
\newblock \emph{arXiv preprint arXiv:2504.16054}, 2025.

\bibitem[Potamias et~al.(2025)Potamias, Zhang, Deng, and
  Zafeiriou]{potamias2025wilor}
R.~A. Potamias, J.~Zhang, J.~Deng, and S.~Zafeiriou.
\newblock Wilor: End-to-end 3d hand localization and reconstruction
  in-the-wild.
\newblock In \emph{2025 IEEE/CVF Conference on Computer Vision and Pattern
  Recognition (CVPR)}, pages 12242--12254. IEEE, 2025.

\bibitem[Prakash et~al.(2024)Prakash, Tu, Chang, and Gupta]{prakash20243d}
A.~Prakash, R.~Tu, M.~Chang, and S.~Gupta.
\newblock 3d hand pose estimation in everyday egocentric images.
\newblock In \emph{European Conference on Computer Vision}, pages 183--202.
  Springer, 2024.

\bibitem[Ren et~al.(2026)Ren, Song, Zhao, Wang, Liu, Dai, Guo, Shen, Yu, Lu,
  et~al.]{ren2026infinihand}
K.~Ren, K.~Song, W.~Zhao, Y.~Wang, Y.~Liu, B.~Dai, H.~Guo, C.~Shen, M.~Yu,
  T.~Lu, et~al.
\newblock {InfiniHand}: Streaming world-space hand motion estimation from
  egocentric video.
\newblock \emph{arXiv preprint arXiv:2609.35743}, 2026.

\bibitem[Romero et~al.(2022)Romero, Tzionas, and Black]{romero2022embodied}
J.~Romero, D.~Tzionas, and M.~J. Black.
\newblock Embodied hands: Modeling and capturing hands and bodies together.
\newblock \emph{arXiv preprint arXiv:2201.02610}, 2022.

\bibitem[Teed and Deng(2021)]{teed2021droid}
Z.~Teed and J.~Deng.
\newblock Droid-slam: Deep visual slam for monocular, stereo, and rgb-d
  cameras.
\newblock \emph{Advances in neural information processing systems},
  34:\penalty0 16558--16569, 2021.

\bibitem[Wan et~al.(2025)Wan, Wang, Ai, Wen, Mao, Xie, Chen, Yu, Zhao, Yang,
  et~al.]{wan2025wan}
T.~Wan, A.~Wang, B.~Ai, B.~Wen, C.~Mao, C.-W. Xie, D.~Chen, F.~Yu, H.~Zhao,
  J.~Yang, et~al.
\newblock {Wan}: Open and advanced large-scale video generative models.
\newblock \emph{arXiv preprint arXiv:2503.20314}, 2025.

\bibitem[Wang et~al.(2026)Wang, Jin, Liu, Ouyang, Wei, Zeng, Huang, Shen, and
  Pan]{wang2026surprising}
Y.~Wang, C.~Jin, Y.~Liu, W.~Ouyang, T.~Wei, Z.~Zeng, S.~Huang, Z.~Shen, and
  X.~Pan.
\newblock The surprising effectiveness of video diffusion models for hand
  motion reconstruction.
\newblock \emph{arXiv preprint arXiv:2606.30308}, 2026.

\bibitem[Wu et~al.(2026)Wu, Guo, Jiang, Jiang, Li, Yang, Duan, Xue, Yin, Gao,
  et~al.]{wu2026perceive}
Z.~Wu, C.~Guo, T.~Jiang, Z.~Jiang, Z.~Li, L.~Yang, L.~Duan, Y.~Xue, H.~Yin,
  S.~Gao, et~al.
\newblock Perceive, predict, and plan: a unified world action model for
  egocentric dexterous manipulation.
\newblock \emph{arXiv preprint arXiv:2610.22363}, 2026.

\bibitem[Yang et~al.(2023)Yang, Nagrani, Seo, Miech, Pont-Tuset, Laptev, Sivic,
  and Schmid]{yang2023vid2seq}
A.~Yang, A.~Nagrani, P.~H. Seo, A.~Miech, J.~Pont-Tuset, I.~Laptev, J.~Sivic,
  and C.~Schmid.
\newblock Vid2seq: Large-scale pretraining of a visual language model for dense
  video captioning.
\newblock In \emph{2023 IEEE/CVF Conference on Computer Vision and Pattern
  Recognition (CVPR)}, pages 10714--10726. IEEE, 2023.

\bibitem[Yi et~al.(2021)Yi, Wen, and Jiang]{yi2021asformer}
F.~Yi, H.~Wen, and T.~Jiang.
\newblock Asformer: Transformer for action segmentation.
\newblock \emph{arXiv preprint arXiv:2110.08568}, 2021.

\bibitem[Yin et~al.(2023)Yin, Zhang, Chen, Cai, Yu, Wang, Chen, and
  Shen]{yin2023metric3d}
W.~Yin, C.~Zhang, H.~Chen, Z.~Cai, G.~Yu, K.~Wang, X.~Chen, and C.~Shen.
\newblock Metric3d: Towards zero-shot metric 3d prediction from a single image.
\newblock In \emph{2023 IEEE/CVF International Conference on Computer Vision
  (ICCV)}, pages 9009--9019. IEEE, 2023.

\bibitem[Yu et~al.(2025)Yu, Zafeiriou, and Birdal]{yu2025dyn}
Z.~Yu, S.~Zafeiriou, and T.~Birdal.
\newblock Dyn-hamr: Recovering 4d interacting hand motion from a dynamic
  camera.
\newblock In \emph{2025 IEEE/CVF Conference on Computer Vision and Pattern
  Recognition (CVPR)}, pages 27716--27726. IEEE, 2025.

\bibitem[Zawalski et~al.(2024)Zawalski, Chen, Pertsch, Mees, Finn, and
  Levine]{zawalski2024robotic}
M.~Zawalski, W.~Chen, K.~Pertsch, O.~Mees, C.~Finn, and S.~Levine.
\newblock Robotic control via embodied chain-of-thought reasoning.
\newblock \emph{arXiv preprint arXiv:2407.08693}, 2024.

\bibitem[Zhang et~al.(2025)Zhang, Deng, Ma, and Potamias]{zhang2025hawor}
J.~Zhang, J.~Deng, C.~Ma, and R.~A. Potamias.
\newblock Hawor: World-space hand motion reconstruction from egocentric videos.
\newblock In \emph{2025 IEEE/CVF Conference on Computer Vision and Pattern
  Recognition (CVPR)}, pages 1805--1815. IEEE, 2025.

\bibitem[Zhou et~al.(2019)Zhou, Barnes, Lu, Yang, and Li]{zhou2019continuity}
Y.~Zhou, C.~Barnes, J.~Lu, J.~Yang, and H.~Li.
\newblock On the continuity of rotation representations in neural networks.
\newblock In \emph{2019 IEEE/CVF Conference on Computer Vision and Pattern
  Recognition (CVPR)}, pages 5738--5746. IEEE, 2019.

\bibitem[Zhu et~al.(2026)Zhu, Cai, Wang, Yang, Liu, Chen, and He]{zhu2026mint}
Z.~Zhu, W.~Cai, Y.~Wang, Z.~Yang, Y.~Liu, J.~Chen, and G.~He.
\newblock Mint: A unified model for world-space camera and hand motion
  estimation from scalable egocentric pipeline supervision.
\newblock \emph{arXiv preprint arXiv:2609.04958}, 2026.

\end{thebibliography}

%%%%%%%%%%%%%%%%%%%%%%%%%%%%%%%%%%%%%%%%%%%%%%%%%%%%%%%%%%%%%%%%%%%%%%%%%%%%%%%%
\clearpage
\appendix
\numberwithin{equation}{section}
\setcounter{table}{0}
\renewcommand{\thetable}{A\arabic{table}}

\section{Action Representation, Calibration Conditioning, and One-Step Readout}

\label{app:a}

\subsection{Rigid Wrist-Frame Hand Representation and World Composition}

\label{app:a1}

Each 16-second pose window spans 241 RGB frames sampled at 15~Hz, producing 240 action vectors where action row $k$~$\in$~\{0,\ldots{},239\} aligns with image frame $k$+1. For each hand, the model predicts a camera-space wrist translation $\hat{\mathbf{p}} \in \mathbb{R}^{3}$, a continuous 6D wrist orientation representation \cite{zhou2019continuity} storing the first two columns of the rotation matrix and projected onto SO(3) (via Gram--Schmidt inside differentiable training losses and determinant-corrected SVD at evaluation), and 20 local 3D joint offsets $\hat{\mathbf{l}}_{j}$ expressed in the wrist frame. All 21 camera-space joint coordinates reconstruct via rigid affine transformation:

\begin{equation}
\label{eq:wrist_fk}
\hat{\mathbf{J}}^{\mathrm{cam}}_{0} = \hat{\mathbf{p}}, \qquad \hat{\mathbf{J}}^{\mathrm{cam}}_{j} = \hat{\mathbf{p}} + \hat{\mathbf{R}}\,\hat{\mathbf{l}}_{j}, \quad j = 1, \dots, 20.
\end{equation}

Bypassing MANO parametric forward kinematics during regression keeps every joint gradient direct and well-conditioned across diverse hand morphologies; neutral-shape MANO meshes are fitted post-hoc solely for benchmark box-IoU matching and visualization.

Within the same action vector, camera ego-motion is represented redundantly by per-step relative transforms $D_{k} = T_{k}^{-1} T_{k+1}$ and direct first-frame-relative head anchors $A_{k} = T_{0}^{-1} T_{k+1}$, where $T_{k}$ denotes the camera-to-world transform at frame $k$. Chaining predicted deltas from an identity origin yields the camera trajectory in the first-camera frame, which composes with row-aligned camera-space hands to yield world-space trajectories:

\begin{equation}
\label{eq:world_comp}
\hat{T}_{0} = I, \quad \hat{T}_{k+1} = \hat{T}_{k}\,\hat{D}_{k}, \qquad \hat{\mathbf{J}}^{\mathrm{world}}_{k,j} = \hat{\mathbf{R}}_{k+1}\,\hat{\mathbf{J}}^{\mathrm{cam}}_{k,j} + \hat{\mathbf{t}}_{k+1}.
\end{equation}

\medskip\noindent\textbf{Closed-form delta--anchor translation fusion (no optimizer).}\enspace Let ($\hat{\mathbf{R}}^{\mathrm{int}}_{k}$,\,$\hat{\mathbf{t}}^{\mathrm{int}}_{k}$) denote the integrated pose $\hat{T}_{k}$ from Eq.~(A.2) and $\hat{\mathbf{t}}^{\mathrm{anc}}_{k}$ denote the direct anchor translation from $\hat{A}_{k-1}$ (with $\hat{\mathbf{t}}^{\mathrm{anc}}_{0} = \mathbf{0}$). On full unpadded windows, Anneal combines high-frequency delta smoothness with low-frequency anchor stability in closed form via a temporal Gaussian filter $G_{\sigma}$ (30-frame width at 15~Hz, reflect-padded) applied to the translation residual while leaving integrated rotations intact:

\begin{equation}
\label{eq:head_fusion}
\tilde{\mathbf{t}}_{k} = \hat{\mathbf{t}}^{\mathrm{int}}_{k} + G_{\sigma}(\hat{\mathbf{t}}^{\mathrm{anc}} - \hat{\mathbf{t}}^{\mathrm{int}})_{k} - G_{\sigma}(\hat{\mathbf{t}}^{\mathrm{anc}} - \hat{\mathbf{t}}^{\mathrm{int}})_{0}, \qquad \tilde{\mathbf{R}}_{k} = \hat{\mathbf{R}}^{\mathrm{int}}_{k}.
\end{equation}

Subtracting the frame-0 filter offset preserves the exact identity origin ($\tilde{\mathbf{t}}_{0} = \mathbf{0}$); an RMS disagreement guard (>0.5~m between $\hat{\mathbf{t}}^{\mathrm{anc}}$ and $\hat{\mathbf{t}}^{\mathrm{int}}$) falls back to the raw integrated trajectory on outlier windows, and short or padded windows skip filtering. All supervised action channels undergo per-channel affine normalization prior to entering the action connector.

\subsection{Deterministic Zero-Query Clean-Action Regression}

\label{app:a2}

Cosmos~3's pretrained generation tower follows a rectified-flow velocity interface: given clean action $x_{0}$, noise $\epsilon$, and noise level $\sigma$, the standard noisy interpolant and velocity target are $x_{\sigma}$~=~(1$-$$\sigma$)$x_{0}$~+~$\sigma\epsilon$ and $v = \epsilon - x_{0}$, with clean-action estimate $\hat{x}_{0} = x_{\sigma} - \sigma \hat{v}$. To turn this pretrained velocity head into a deterministic, single-forward inverse-dynamics regressor without altering backbone architecture, Anneal sets the action query identically to zero ($x_{\sigma} = 0$) at maximal noise level $\sigma$~$\approx$~1, replaces the training velocity target with $v^{*} = -x_{0}/\sigma$, and weights the velocity residual by $\sigma$:

\begin{equation}
\label{eq:zero_query}
\|\sigma \hat{v} - \sigma v^{*}\|^{2} = \|\hat{x}_{0} - x_{0}\|^{2}, \qquad \hat{x}_{0} = -\sigma \hat{v}.
\end{equation}

This formulation preserves full compatibility with the pretrained velocity head while making the active objective exact clean-action mean-squared error. At inference, a single forward pass simultaneously decodes camera-space hands, relative camera deltas, and direct head anchors with zero sampling stochasticity.

\subsection{Camera-Intrinsics and Optional Stereo-Baseline Conditioning}

\label{app:a3}

To generalize across cameras with widely varying fields of view and aspect ratios, Anneal projects normalized camera intrinsics into a single UND hidden-state token injected in place of a reserved placeholder slot in the pose prompt:

\begin{equation}
\label{eq:intrinsics}
\phi(K) = \left[\log\frac{f_{x}}{f_{0}},\, \log\frac{f_{y}}{f_{0}},\, \frac{c_{x} - W/2}{f_{x}},\, \frac{c_{y} - H/2}{f_{y}}\right], \qquad e_{K} = W_{K}\,\phi(K) + b_{K},
\end{equation}

where $(W, H)$ are the input canvas dimensions and $f_{0}$ is a fixed canvas-convention reference focal length. When calibration is absent, the encoder substitutes a separate learnable null embedding. For stereo-capable captures, the linear projection extends by two columns encoding view presence and logarithmic focal-baseline product log($f_{\mathrm{true}}\,\|\mathbf{t}_{\mathrm{LR}}\|$), while the frozen Wan~2.2 VAE encodes the right RGB view with a learned right-view token embedding and scalar attention key bias in GEN. Crucially, no external stereo depth-patch encoder is used; in monocular operation, the stereo columns vanish identically so the exact four-feature monocular path is preserved. During training, randomized focal/zoom, aspect-ratio bucket, principal-point shift, and SE(3)-consistent virtual camera-rotation augmentations (applied only to eligible monocular pinhole samples, warping pixels by $K\,R\,K^{-1}$ and conjugating camera deltas and anchors) encourage invariance to camera geometry while keeping metric depth anchored to physical intrinsics.

%%%%%%%%%%%%%%%%%%%%%%%%%%%%%%%%%%%%%%%%%%%%%%%%%%%%%%%%%%%%%%%%%%%%%%%%%%%%%%%%
\section{Supervision Design and Simultaneous Co-Training Mechanics}

\label{app:b}

\subsection{Masked Action Regression and Multi-Horizon Camera Supervision}

\label{app:b1}

The primary pose objective applies elementwise masked, channel-weighted regression over the clean-action residual (Eq.~\eqref{eq:zero_query}), normalized per clip by the count of valid supervised elements so missing hands, unannotated camera frames, or padded tails never inject false zero targets:

\begin{equation}
\label{eq:loss_act}
\mathcal{L}_{\mathrm{act}} = \frac{1}{B} \sum_{i=1}^{B} \left[ \frac{\sum_{t,d} m_{i,t,d}\, w_{d}\, (\hat{x}_{0,i,t,d} - x_{0,i,t,d})^{2}}{\max\!\left(1,\, \sum_{t,d} m_{i,t,d}\right)} \right],
\end{equation}

where channel weights $w_{d}$ emphasize metric wrist translation and orientation channels.

To prevent small per-step camera delta errors from compounding over 16~seconds, Anneal adds a multi-horizon metric camera supervision term computed directly on the decoded single-step poses $\hat{P}$ and direct anchors $\hat{A}$. For any pair of poses $(P, Q)$, the combined translation-and-geodesic discrepancy is

\begin{equation}
\label{eq:pose_err}
E(P, Q) = \sum_{a \in \{x,y,z\}} \operatorname{SmoothL1}_{\delta}\!\left(t^{P}_{a} - t^{Q}_{a}\right) + \operatorname{SmoothL1}_{\delta}\!\left(\gamma\,\theta\!\left((R^{P})^{\top} R^{Q}\right)\right),
\end{equation}

where $\gamma$ converts radian geodesic rotation error into a common metric length scale alongside meter translations. The total head loss combines relative pose errors across short horizons (1~s and 4~s, both translation and rotation), long-horizon translation errors (8~s and 16~s, whose gradients propagate through rotation composition), direct supervision on the first-frame anchor $\hat{A}$, and a self-consistency term tying integrated deltas $\hat{P}$ to direct anchors $\hat{A}$.

\subsection{Ray-Consistent Independent 2D Reprojection and Peripheral Gating}

\label{app:b2}

In heterogeneous real-world capture corpora, 3D motion-capture or rig-calibrated hand labels can exhibit systematic image-plane discrepancies at high viewing eccentricities. Rather than relying solely on GT-derived forward-kinematic projections---which add no new visual evidence---Anneal supervises the 2D projection of decoded wrists and fingertips against independent image-space keypoint detections on the exact selected RGB frame:

\begin{equation}
\label{eq:loss_2d}
r_{ithj} = \frac{\pi\!\left(K^{\mathrm{true}}_{i}\,\operatorname{detach}_{z}(\hat{\mathbf{J}}_{ithj})\right) - \mathbf{u}_{ithj}}{\sqrt{H_{i}^{2} + W_{i}^{2}}}, \qquad \mathcal{L}_{\mathrm{2D}} = \frac{\sum q_{ithj}\,m_{ithj}\,\lambda_{i}\,\rho_{\beta}(r_{ithj})}{\sum q_{ithj}\,m_{ithj} + \epsilon}.
\end{equation}

Two subtle design choices make this loss effective in practice. First, detaching camera-frame depth $z$ inside the perspective projection ($\operatorname{detach}_{z}$) restricts gradients strictly to lateral ray alignment, preventing 2D image-space noise from inducing spurious depth shifts while leaving all 3D depth supervision intact. Second, on capture domains prone to wide-angle peripheral calibration offsets, an eccentricity-gated mask suppresses conflicting 3D wrist-position loss at steep viewing angles ($\geq$40$^{\circ}$) \emph{only} when a corroborated independent 2D wrist label is active and passes an intrinsic-normalized outlier jump guard; fingers, wrist orientation, and uncorroborated frames retain full 3D supervision.

\subsection{Action Language Objectives and Exposure-Bias Mitigation}

\label{app:b3}

Because different tokens in our explicit dual-slot grammar carry sharply different semantic stakes---a single dropped carry symbol (\texttt{=}), premature terminal release, or missed hand transition alters the parsed timeline far more than an article or preposition---Anneal trains the action language branch with role-weighted next-token cross-entropy normalized by supervised token count $N$~=~|$S$| per clip:

\begin{equation}
\label{eq:loss_lang}
\mathcal{L}_{\mathrm{CE}} = \frac{1}{N} \sum_{j \in S} w_{j}\bigl[-\log p(y_{j} \mid y_{<j}, V)\bigr], \qquad \mathcal{L}_{\mathrm{UL}} = \frac{1}{N} \sum_{j \in U} \alpha_{j}\bigl[-\log\bigl(1 - p_{j}(\mathrm{stale})\bigr)\bigr],
\end{equation}

where $S$ excludes masked prompt and synthetic-prefix tokens while including end-of-sequence termination. To counter autoregressive exposure bias in extended action-language training, we pair two targeted mechanisms: (1)~\emph{carry-safe structured prefix corruption}, which injects synthetic no-op respelling or heading-loop prefixes (masked from CE) while repairing any downstream \texttt{=} carry references across the seam so the supervised suffix remains semantically valid; and (2)~\emph{bounded negative-token unlikelihood} $\mathcal{L}_{\mathrm{UL}}$ on eligible no-op contrast positions $U$, where the per-token weight is capped relative to that token's own cross-entropy weight via $\alpha_{j}$~=~min($\alpha$,\,$c\,w_{j}$), preventing unlikelihood gradients from overpowering positive likelihood learning. Consistent with our commercial-confidentiality policy, exact per-role scalar weights and proprietary training-mix proportions are omitted; the mathematical form and relative weighting principles above fully characterize the mechanism.

\subsection{Simultaneous Optimizer Ownership and Gradient Accumulation}

\label{app:b4}

In simultaneous co-training, the frozen 15.2B backbone is instantiated once in memory. Low-rank adapters ($r = 16$, $\alpha = 32$ on UND and visual/LM-head projections; higher-rank GEN adapters for continuous 3D regression) are assigned to two strictly disjoint AdamW optimizers: the language optimizer owns the shared UND attention+MLP adapters alongside AR-only visual and LM-head adapters, while the pose optimizer owns GEN attention+MLP adapters, bidirectional action connectors, and the intrinsics/stereo encoder. Every optimization step accumulates pose gradients first (flowing through the differentiable UND$\rightarrow$GEN K/V interface directly into the shared UND adapters without detachment), accumulates language gradients second into the same shared tensors, and steps both optimizers after gradient clipping. Disjoint parameter ownership guarantees zero double-stepping while allowing both tasks to shape the shared representation at every update.

%%%%%%%%%%%%%%%%%%%%%%%%%%%%%%%%%%%%%%%%%%%%%%%%%%%%%%%%%%%%%%%%%%%%%%%%%%%%%%%%
\section{Visual Bundle Adjustment, IMU Fusion Ordering, and Long-Video Stitching}

\label{app:c}

\subsection{Metric-Initialized KLT Bundle Adjustment}

\label{app:c1}

Because Anneal's raw camera predictions already lie on metric scale (0.941 / 0.987 arc-length ratios on ARCTIC / HOT3D), post-hoc refinement needs neither heavy SLAM front-ends nor external depth networks. Given an input window and calibrated intrinsics, our optional geometric refinement extracts sparse KLT optical-flow tracks from static background regions (masking predicted hand footprints) and runs sliding-window visual bundle adjustment initialized directly from Anneal's predicted camera poses. This lightweight pass removes residual high-frequency orientation jitter (e.g., cutting ARCTIC RPE-R from 2.28$^{\circ}$ to 0.56$^{\circ}$ and HOT3D RPE-R from 1.81$^{\circ}$ to 0.60$^{\circ}$) while preserving the model's metric scale. A geometric sanity guard monitors reprojection residuals and trajectory consistency, automatically retaining the raw model trajectory on textureless or motion-blurred windows where visual tracking is ill-conditioned.

\subsection{Principled Ordering of Optional IMU Orientation Factors}

\label{app:c2}

When head-mounted recordings include synchronized gyroscope and accelerometer streams, inertial cues can further stabilize camera orientation---provided they enter the optimization in the right order. Anneal's neural backbone remains purely visual (no IMU features are fed into the network), keeping the model hardware-agnostic. At inference, optional IMU measurements are incorporated via a two-stage serving pipeline with an explicit extrinsic-consistency pre-check: (1)~before fusion, the pipeline checks angular consistency between visual motion and calibrated IMU-to-head extrinsics against a 20$^{\circ}$ rejection threshold, cleanly falling back to vision-only BA whenever sensor calibration is mismatched; (2)~when calibration passes, inertial measurements enter as \emph{soft orientation factors jointly inside visual BA} rather than as a post-BA filter.

Controlled ordering ablations on a 20-clip real-sensor diagnostic suite confirm why this ordering is critical: applying an IMU orientation filter \emph{after} visual BA overwrites accurate visual constraints and worsens median orientation error from \textbf{0.441$^{\circ}$ to 0.723$^{\circ}$} (degrading 16 of 19 BA-accepted clips), whereas solving soft IMU factors \emph{inside} BA reduces median orientation error to \textbf{0.312$^{\circ}$}. Only when visual BA is rejected by the guard does the pipeline fall back to IMU-filtered raw model orientations.

\subsection{Overlapping Sliding-Window Stitching for Long Recordings}

\label{app:c3}

Recordings longer than 16~seconds are processed as overlapping 241-frame windows (31-frame overlap, 15.0~s stride). For world-space geometry, adjacent windows are aligned across the interior of their overlap via Sim(3)/SE(3) pose-graph stitching while skipping boundary edge frames, reducing handoff residuals from 10.33~mm / 1.30$^{\circ}$ (naive boundary anchoring) to \textbf{5.11~mm / 0.53$^{\circ}$} (mean overlap residual 2.10~mm / 0.31$^{\circ}$) and producing smooth frame-to-frame seam transitions (0.45--1.77~mm). For action language, per-window dual-slot timelines are spliced at the midpoint of each overlap while resolving any \texttt{=} carry markers across the seam so no unresolved continuation symbols remain in the stitched output.

%%%%%%%%%%%%%%%%%%%%%%%%%%%%%%%%%%%%%%%%%%%%%%%%%%%%%%%%%%%%%%%%%%%%%%%%%%%%%%%%
\section{Evaluation Protocols, Metric Definitions, and Calibration Sensitivity}

\label{app:d}

\subsection{Camera-Space Hand Pose Protocol}

\label{app:d1}

Following ViDiHand \cite{wang2026surprising}, predicted hands are matched to ground-truth hands of the same handedness via greedy 2D bounding-box IoU ($\geq$0.1, with ground-truth boxes enlarged by 10\%) computed from projected MANO meshes. Methods outputting a presence score filter detections at 0.5; detector-free methods (HaWoR, Anneal) score every output. Ground-truth hands with zero joints inside the image frame are excluded. For Anneal, a neutral-shape MANO hand is fitted to the predicted 21 joints solely for box matching and global orientation scoring.

\begin{itemize}
\item \textbf{Detection:} Frame accuracy (Acc) is the fraction of frames containing at least one visible hand in which every visible hand is matched with zero false positives; Rec and F1 aggregate over individual hand instances.
\item \textbf{3D Pose \& Orientation:} MP (mm) is wrist-root-relative mean per-joint position error; PA (mm) applies per-hand Procrustes alignment; GO (deg) is global hand orientation geodesic error; CT (m) is camera-space wrist translation error; EP (px) is 2D keypoint reprojection error at evaluation resolution (note that EP scales linearly with evaluation focal length---578~px on ARCTIC vs. 170~px on HOT3D---and is therefore not directly comparable across datasets); Jit (mm/frame$^{2}$) measures the mean magnitude of second temporal joint differences.
\item \textbf{Coverage-penalized (\texttt{-p}) metrics:} Every missed ground-truth hand is scored against a canonical rest-pose MANO hand placed at the camera origin, unifying recall and precision into a single geometric metric.
\end{itemize}

\subsection{World-Space Camera and Hand Protocols}

\label{app:d2}

Camera trajectories are evaluated across all 211 windows of ARCTIC and HOT3D without scale fitting. RPE-T (mm) and RPE-R (deg) report per-window RMSE between relative camera poses 1~second apart (mean and median across windows). The arc-length ratio divides predicted trajectory length by ground-truth length measured across 1-second nodes (1.0 is ideal). World-space hands align predicted and ground-truth 21-joint tracks via proper SE(3) transformation on frames where all compared methods produce a true positive (requiring $\geq$3 common frames per track, yielding 70 tracks on ARCTIC and 346 on HOT3D): W-MPJPE (W, mm) fits SE(3) on the first evaluated frame, WA-MPJPE (WA, mm) fits one SE(3) over the entire track, and RTE (\%) divides WA-aligned wrist error by maximum ground-truth wrist displacement. For reference, composing Anneal's camera-space hands with ground-truth cameras yields W/WA/RTE of 52.6 / 20.0~mm / 6.09\% on ARCTIC and 56.6 / 19.8~mm / 5.45\% on HOT3D, confirming that visual BA closes most of the gap to oracle camera poses.

\subsection{AnnealBench Direct Visual Verification Protocol}

\label{app:d3}

AnnealBench evaluates candidate dual-hand action timelines directly against raw egocentric video without requiring human ground-truth transcripts. Given a video clip and parsed timeline text, a vision-language judge (MiniMax-M3, temperature~0) inspects sampled frames across eight weighted verification components (Table~\ref{tab:ab-weights}). The composite score is the weighted average of available components scaled to 0--100, with weights of absent components renormalized across remaining dimensions.

\begin{table}[t]
\centering
\caption{\textbf{AnnealBench evaluation dimensions and weights.} Transition precision uses paired-frame binary voting with median aggregation; anti-lock weights segments by duration and caps scores under repetitive drift.}
\label{tab:ab-weights}
\footnotesize
\setlength{\tabcolsep}{5pt}
\begin{tabularx}{\textwidth}{@{}llc>{\RaggedRight\arraybackslash}X@{}}
\toprule
\textbf{Dimension} & \textbf{Pillar} & \textbf{Weight} & \textbf{Visual Verification Target} \\
\midrule
\textbf{Anti-Lock (\texttt{lock})} & Temporal fidelity & 0.25 & Distinguishes genuine sustained action from stale/repetitive label lock. \\
\textbf{Marked Transitions (\texttt{switch\_marked})} & Temporal fidelity & 0.15 & Verifies each declared hand-action boundary against paired RGB frames. \\
\textbf{Missed Transitions (\texttt{switch\_missed})} & Temporal fidelity & 0.10 & Detects visible physical action switches omitted by the timeline. \\
\textbf{Temporal Coverage (\texttt{coverage})} & Visual grounding & 0.15 & Fraction of active manipulation duration accounted for by valid labels. \\
\textbf{State Consistency (\texttt{state})} & Visual grounding & 0.15 & Agreement between declared object/hand states and observed RGB frames. \\
\textbf{Description Specificity (\texttt{specificity})} & Visual grounding & 0.12 & Concrete naming of manipulated objects and attributes over generic phrases. \\
\textbf{Entity Grounding (\texttt{grounding})} & Visual grounding & 0.05 & Visual existence of entities referenced in the timeline. \\
\textbf{Structural Validity (\texttt{structure})} & Syntax & 0.03 & Monotonic time intervals, valid dual-slot format, and clean termination. \\
\bottomrule
\end{tabularx}
\end{table}

Each verification point aggregates repeated visual votes by median to stabilize scoring; because multimodal LLM judges still carry modest run-to-run variance, small single-digit gaps are treated conservatively, whereas substantive quality differences (such as action lock or major omissions) separate cleanly. The full benchmark scorer, reproduction code, and evaluation API will be released open source under the MIT license without proprietary reference media.

\subsection{Calibration Sensitivity and Frame-Rate Invariance}

\label{app:d4}

To verify the role of the camera-intrinsics token, we compare known-calibration versus null-calibration inference on matched four-clip diagnostic slices across ARCTIC, HOT3D, and EgoStandard. Hiding camera intrinsics (activating the learned null token) increases ARCTIC camera-space wrist depth error from \textbf{24.2~mm to 56.2~mm}, while root-relative finger articulation (MP and PA) remains virtually unchanged---confirming that the intrinsics token specifically anchors absolute metric depth without entangling local finger pose. Separately, evaluating input frame-rate normalization (30~fps raw video resampled to 15~fps versus native 15~fps clips) alters 3D hand error by only \textbf{0.10~mm}, verifying temporal resampling invariance in production serving.

\end{document}